\documentclass[10pt,twocolumn,letterpaper]{article}

\usepackage[letterpaper,textwidth=6.875in,textheight=8.94in,columnsep=0.3125in,centering]{geometry}
\usepackage[T1]{fontenc}
\usepackage{times}
\usepackage{xspace}
\usepackage[dvipsnames]{xcolor}
\usepackage{graphicx}
\usepackage{amsmath,amssymb}
\usepackage{booktabs}
\usepackage[numbers,sort&compress]{natbib}
\usepackage[hyphens]{url}
\usepackage[format=plain,labelformat=simple,labelsep=period,font=small,compatibility=false]{caption}
\usepackage[font=footnotesize,skip=3pt,subrefformat=parens]{subcaption}
\usepackage[shortlabels,inline]{enumitem}
\setlist[itemize]{noitemsep,leftmargin=*,topsep=0em}
\setlist[enumerate]{noitemsep,leftmargin=*,topsep=0em}
\usepackage{titlesec}
\titleformat{\section}{\large\bfseries}{\thesection}{0.6em}{}
\titleformat{\subsection}{\normalsize\bfseries}{\thesubsection}{0.6em}{}
\titleformat{\subsubsection}{\normalsize\bfseries}{\thesubsubsection}{0.6em}{}
\titlespacing*{\section}{0pt}{10pt plus 2pt minus 2pt}{6pt plus 1pt minus 1pt}
\titlespacing*{\subsection}{0pt}{8pt plus 2pt minus 2pt}{4pt plus 1pt minus 1pt}
\titlespacing*{\subsubsection}{0pt}{6pt plus 2pt minus 2pt}{3pt plus 1pt minus 1pt}

\makeatletter
\DeclareRobustCommand\onedot{\futurelet\@let@token\@onedot}
\def\@onedot{\ifx\@let@token.\else.\null\fi\xspace}

\def\etal{\emph{et al}\onedot}
\makeatother

\usepackage{cuted}

\usepackage{currfile}

\usepackage{caption}
\usepackage{colortbl}
\usepackage{enumitem}
\usepackage{pifont}

\newcolumntype{C}[1]{>{\centering\arraybackslash}p{#1}}

\usepackage{listings}
\lstdefinestyle{promptjson}{basicstyle=\ttfamily\scriptsize,breaklines=true,columns=fullflexible,keepspaces=true,showstringspaces=false,frame=none,backgroundcolor=\color{black!4},xleftmargin=3pt,xrightmargin=3pt,aboveskip=3pt,belowskip=3pt}
\usepackage{tcolorbox}
\tcbuselibrary{skins,breakable}
\tcbset{cardsplit/.style={breakable}}
\newcommand{\cardnobreak}{\tcbset{cardsplit/.style={unbreakable}}}
\newcommand{\cardpair}[1]{\tcbset{cardsplit/.style={unbreakable,equal height group=#1}}}
\tcbset{cardbase/.style={enhanced,cardsplit,boxrule=0.5pt,arc=2pt,left=5pt,right=5pt,top=4pt,bottom=4pt,toptitle=2pt,bottomtitle=2pt,fonttitle=\sffamily\bfseries\footnotesize,fontupper=\footnotesize,before upper={\setlength{\parskip}{3pt}\setlength{\parindent}{0pt}},before skip=6pt,after skip=8pt}}
\newtcolorbox{promptcard}[1]{cardbase,colback=white,colframe=cvprblue!55,colbacktitle=cvprblue!10,coltitle=cvprblue!60!black,title={#1}}
\newtcolorbox{datacard}[2][gray]{cardbase,colback=white,colframe=#1,colbacktitle=#1!12,coltitle=black!80,title={#2}}
\newtcolorbox{promptexample}{enhanced,colback=black!3,frame hidden,arc=1pt,left=4pt,right=4pt,top=2pt,bottom=2pt,fontupper=\scriptsize,before upper={\setlength{\parskip}{1pt}\setlength{\parindent}{0pt}},before skip=2pt,after skip=2pt}
\newcommand{\ph}[1]{\textcolor{BrickRed}{\textsf{\{#1\}}}}
\newcommand{\tg}[1]{\texttt{\textless#1\textgreater}}
\newcommand{\vlab}[1]{\colorbox{cvprblue!12}{\scriptsize\sffamily #1}}
\newcommand{\promptcode}[1]{\lstinputlisting[style=promptjson]{#1}}
\newenvironment{promptlist}{\begin{itemize}[leftmargin=1.2em,itemsep=1pt,topsep=1pt,parsep=0pt]}{\end{itemize}}
\newenvironment{promptop}{\par\leftskip=1em\relax}{\par}
\newcommand{\tsline}[2]{\par\noindent\hangindent=6.6em\hangafter=1\makebox[6.6em][l]{\textcolor{cvprblue}{\sffamily\scriptsize #1}}#2}
\newcommand{\tagline}[1]{\par\noindent{\ttfamily\scriptsize #1}\par}
\newcommand{\metaline}[1]{\par\noindent\textit{#1}}
\newcommand{\ymark}{{\color{ForestGreen}\ding{51}}}
\newcommand{\nmark}{{\color{gray}\ding{55}}}
\definecolor{sftrow}{RGB}{255,250,242}
\definecolor{pilotrow}{RGB}{253,242,224}
\newcommand{\gain}[1]{\textsubscript{\color{ForestGreen}#1}}
\newcommand{\loss}[1]{\textsubscript{\color{BrickRed}--#1}}
\newlength{\numw}
\newlength{\gainw}
\newif\ifgainset
\definecolor{step1}{HTML}{72A7CF}
\definecolor{step2}{HTML}{D8BA76}
\definecolor{step3}{HTML}{C8765E}
\definecolor{step4}{HTML}{4275A5}
\DeclareRobustCommand{\stepc}[1]{\tikz[baseline={([yshift=-0.33em]c.center)}]\node[circle,fill=step#1,text=white,inner sep=0pt,minimum size=1.0em,font=\sffamily\scriptsize\bfseries](c){#1};}
\usepackage{pgfplots}
\pgfplotsset{compat=1.18}
\usepgfplotslibrary{groupplots}
\usetikzlibrary{calc}

\usepackage{siunitx}
\definecolor{cvprblue}{rgb}{0.21,0.49,0.74}
\usepackage[breaklinks,colorlinks,allcolors=cvprblue]{hyperref}

\title{\texorpdfstring{\raisebox{-0.3\height}{\includegraphics[height=1.6em]{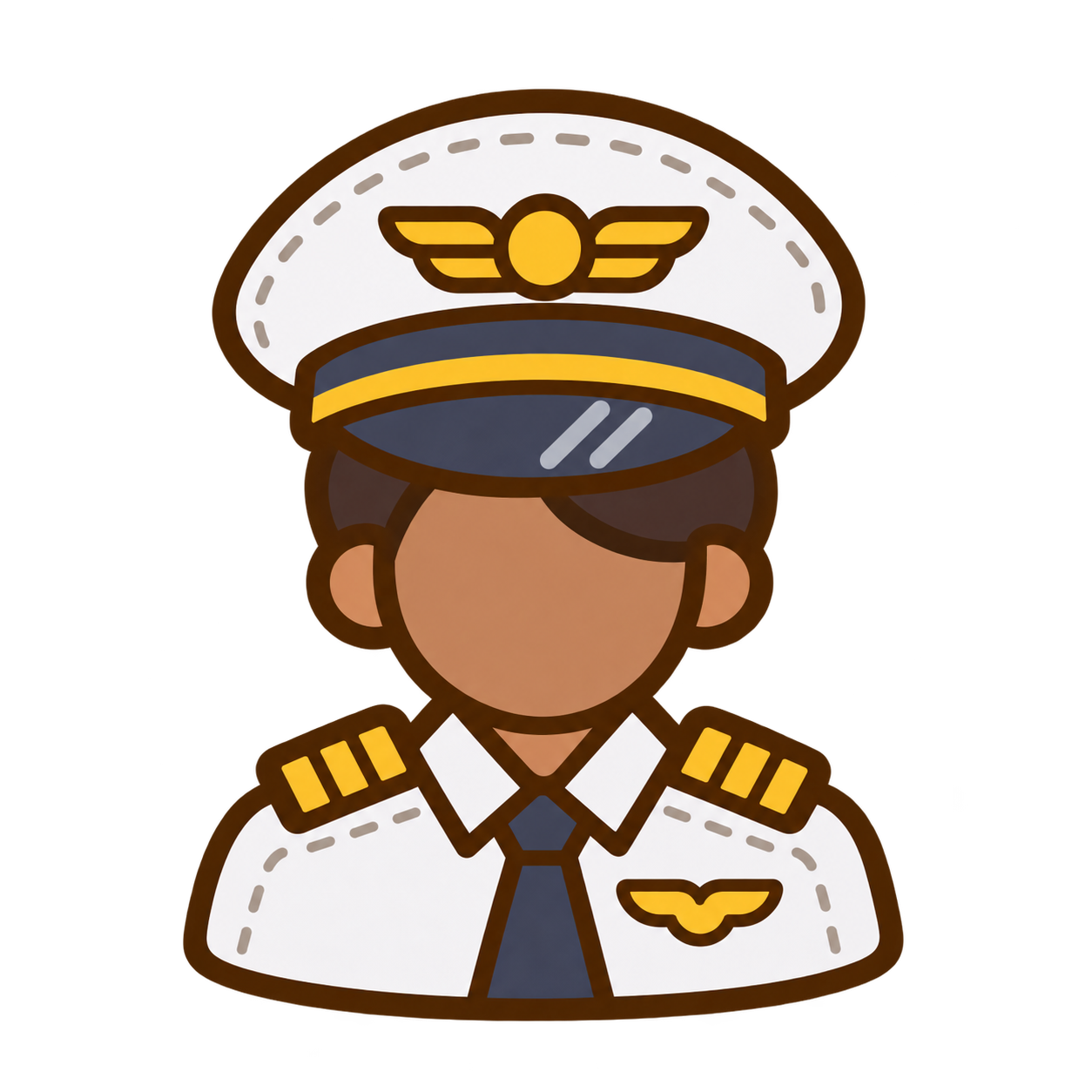}}\hspace{0.3em}}{}PILOT: Privileged-Information Learning Over Textual Simulation for Video Moment Retrieval}
\author{%
  Kun Wang\textsuperscript{1}\quad
  Yongkang Wong\textsuperscript{1}\quad
  Zongyao Li\textsuperscript{2}\quad
  Satoshi Yamazaki\textsuperscript{2}\\
  Jianquan Liu\textsuperscript{2}\quad
  Mohan Kankanhalli\textsuperscript{1}\\[0.6em]
  {\normalsize\textsuperscript{1}National University of Singapore\quad
  \textsuperscript{2}NEC Corporation}%
}
\date{}

\begin{document}
\twocolumn[{%
  \maketitle
  \vspace{1em}
}]

\suppressfloats[t]
\begin{abstract}
Video moment retrieval aims to localize the specific temporal segment in an untrimmed video described by a natural-language query.
While recent multimodal large language models (MLLMs) generate intermediate reasoning steps prior to answering, their training objectives primarily reward the final predicted moment, leaving the reasoning indirectly supervised, hard to control, and weakly coupled to the prediction.
To supervise it directly, we turn to learning using privileged information (LUPI), which suggests an ideal teacher: the world model behind the video, which knows why each answer is right and how it would change.
In practice, however, real videos rarely support this ideal, as their events are neither precisely observable nor controllable at will.
We therefore propose Privileged-Information Learning Over Textual Simulation (PILOT), which trains MLLMs on simulated textual videos rendered from LLM-generated event timelines.
Each timeline provides two forms of supervision: (1) knowledge transfer, which supervises the supporting evidence and rewards predictions grounded in the model's reasoning; and (2) similarity control, which edits the timeline and rewards predictions that shift or remain invariant accordingly.
Without additional training on real videos, PILOT improves general-purpose and dedicated moment retrieval models across three benchmarks, especially on queries involving event relations.
Further analysis suggests that PILOT encourages predictions to rely more on the model's internal reasoning.
Project page: \url{https://www.khylon.wang/paper/pilot}.
\end{abstract}

\section{Introduction}
\label{sec:introduction}

Video moment retrieval asks a model to find, in an untrimmed video, the moment described by a natural-language query.
Multimodal large language models (MLLMs) have become a leading approach to this task.
They are post-trained with reinforcement learning to match the annotated moment~\cite{wang2025time,yan2025videochat}, and recent ones write timestamped reasoning before answering~\cite{zheng2026temporal,li2026timethink}.

\begin{figure}[t]
\centering
\includegraphics[width=\linewidth]{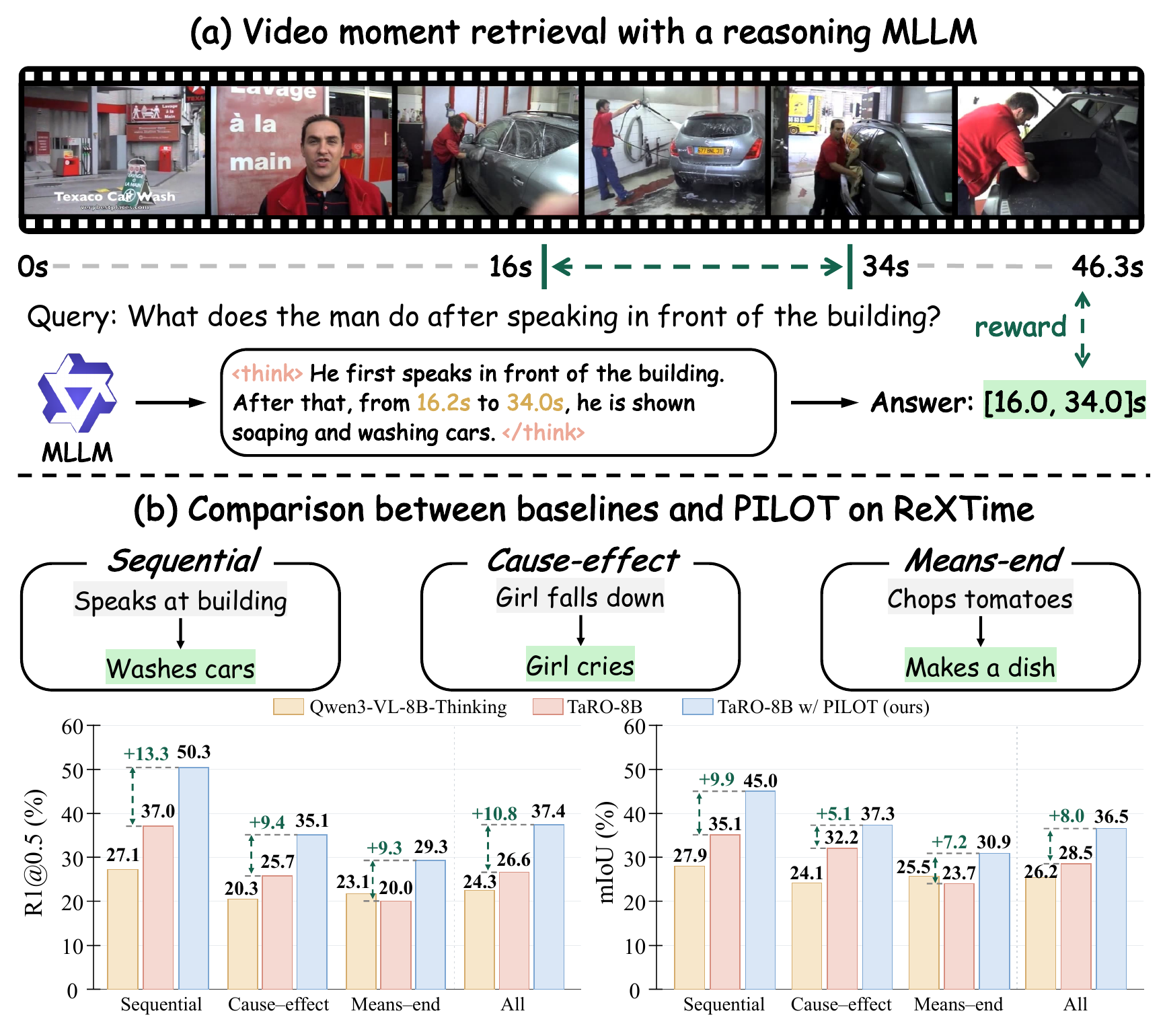}
\caption{(a) A reasoning MLLM whose reward checks only the predicted moment's timestamp. (b) R1@0.5 and mIoU on ReXTime, where each moment is defined through another event.}
\label{fig:teaser}
\vspace{-1mm}
\end{figure}

Yet these models learn to reason mainly through rewards on their answers, which say little about what good reasoning looks like.
In Figure~\ref{fig:teaser}(a), a model must first find when the man speaks in front of the building and then the washing that follows.
The annotation gives only the temporal boundaries of the washing: it grades the answer but says nothing about the speech or why the washing starts when it does.
A correct answer thus earns full reward whether or not it follows from the reasoning, and removing the reasoning barely changes accuracy~\cite{zheng2026temporal}.
This gap hurts most when a moment is defined through another event~\cite{chen2024rextime}.
As Figure~\ref{fig:teaser}(b) shows on such queries from ReXTime, a general reasoning MLLM reaches a mean IoU of 26.2\%, and TaRO~\cite{zheng2026temporal}, which also supervises the reasoning with dense captions, reaches only 28.5\%, suggesting that describing the events is not enough without their exact boundaries and how the answer would change if those events changed.

Learning using privileged information (LUPI)~\cite{vapnik2015learning} offers a principled way to bridge this gap.
Beyond supplying the final answer, a teacher explains why the answer is correct and how it would change under different conditions.
This supervision---available during training but not at test time---constitutes privileged information.
In video moment retrieval, a natural teacher is the world model behind the video.
In practice, however, the training videos themselves are ill-suited to serve as this teacher.
First, their event boundaries are inherently ambiguous~\cite{otani2020uncovering}.
Second, obtaining reasoning explanations usually relies on costly human annotation, or on automated models whose outputs are hard to verify.
Third, editing the footage~\cite{moon2026cva,sethuraman2026vital} rarely modifies the internal dynamics of the event itself, such as making the man speak longer.
All three problems share one cause:
\textit{a video records what the world looks like but never writes down its ground truth, so its events are hard to read exactly or rewrite at will.}

\begin{figure}[t]
\centering
\includegraphics[width=\linewidth]{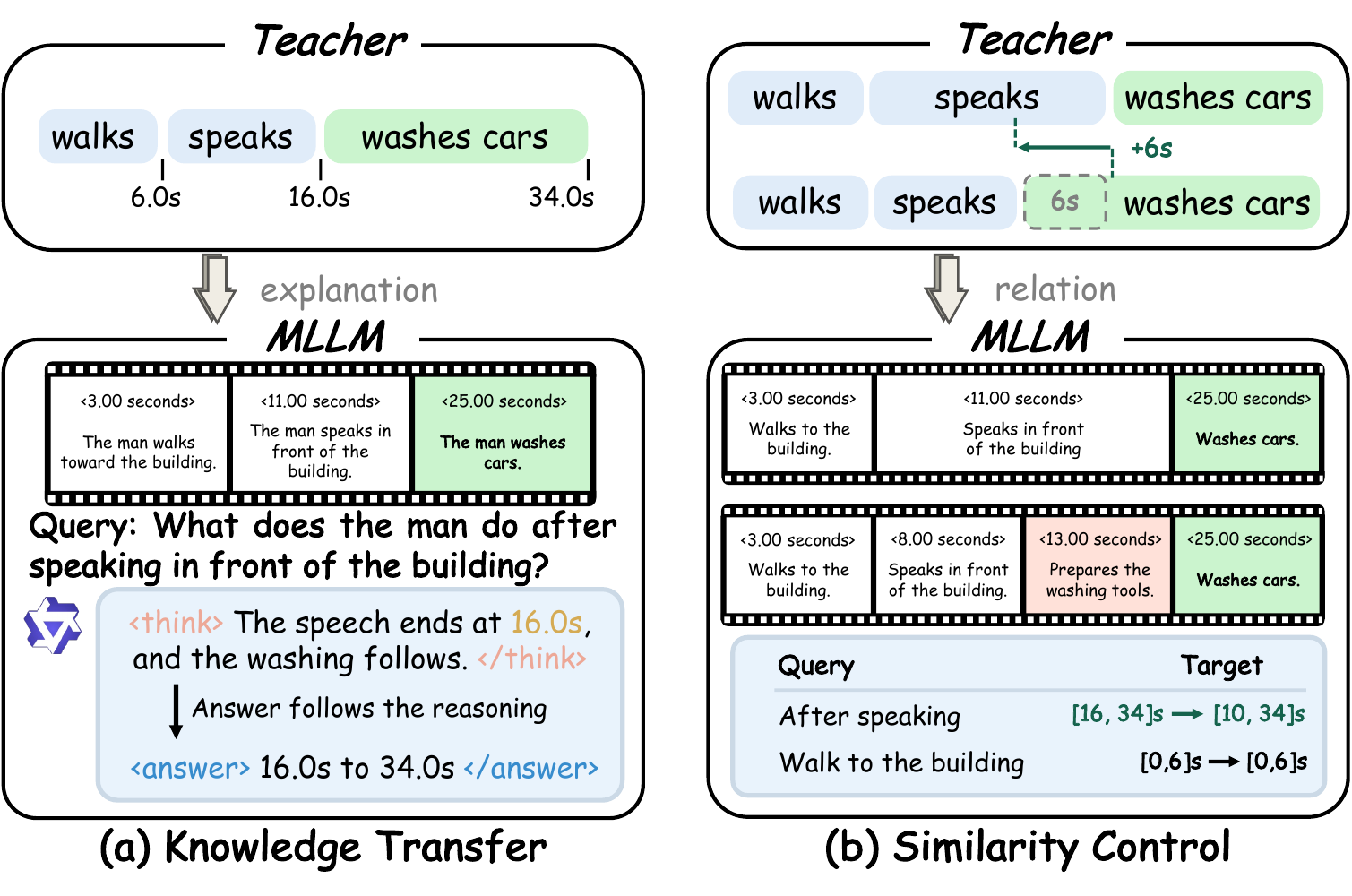}
\caption{(a) Knowledge transfer teaches the events behind each answer and their exact boundaries, so that the answer follows the reasoning. (b) Similarity control edits the timeline and teaches which answers move, by how much, and which stay.}
\label{fig:pilot}
\end{figure}

Our key insight is that this teacher becomes cheaper to build if the world is written first, as a timeline of events, and the video is then described from it in text.
Building on this idea, we propose \textbf{P}rivileged-\textbf{I}nformation \textbf{L}earning \textbf{O}ver \textbf{T}extual Simulation (PILOT), a paradigm in which models learn from written worlds without real-video post-training.
A large language model (LLM) author writes such a timeline with queries, and executing each query yields the exact start and end times of the queried moment.
The timeline is then described as a Tideo~\cite{li2024topa}, a sparse video in text form.
\textit{Like a pilot in a flight simulator, the MLLM sees only the Tideo.}
The timeline is its instructor, who scripted every scenario.
It teaches in two ways inspired by LUPI, as shown in Figure~\ref{fig:pilot}.
In knowledge transfer, it provides target notes for the model's reasoning.
These notes list the events behind each answer with their exact boundaries, and the teacher also rewards the model for writing notes that determine its answer.
In similarity control, it edits the timeline, renders both versions as a pair of \textbf{M}oment \textbf{E}dit \textbf{T}ideos (METs), and recomputes every answer, so the model learns how its answers should move, or stay, from one MET to the other.
Because PILOT changes only the training data and objectives, it can be applied to any MLLM that produces text without architectural changes.

Our contributions are summarized as follows:
\begin{itemize}
\item We identify a supervision gap in reasoning-based moment retrieval: labels supervise the answer but its reasoning only indirectly, and existing supervision rarely states exact event boundaries or how answers should change.
\item Inspired by LUPI, we use a written timeline as privileged information that supervises the evidence behind each answer and, through METs, how answers should change.
\item Without real-video training, PILOT improves general-purpose and dedicated models on three benchmarks beyond answer-only training, most on relational queries.
\end{itemize}

\section{Related Work}
\label{sec:related_work}

\textbf{Video moment retrieval.}
Early moment retrieval models~\cite{moon2023query,lin2023univtg} were designed for the task itself.
Generative video-language models~\cite{ren2024timechat,huang2024vtimellm} then cast moment retrieval as text generation, and later work~\cite{rodriguez2024chrono,li2025universal} improved how they perceive time and handle diverse queries.
Training has advanced in parallel, from reinforcement learning with intersection over union (IoU) rewards~\cite{wang2025time} to refined annotations~\cite{zhang2026timelens} and multi-span rewards~\cite{zhu2026timelens2}.
Across these advances, the supervision remains the annotated moment.
Studies of dataset bias~\cite{otani2020uncovering}, temporal consistency~\cite{jung2025on}, and reasoning across time~\cite{chen2024rextime} suggest that accuracy on this moment hides important failures.
PILOT keeps the moment as the label but also supervises the evidence behind it.

\noindent
\textbf{Supervising temporal reasoning.}
Recent models reason before they answer, and several works supervise this reasoning beyond the final predicted moment.
Some structure it through event representations~\cite{guo2025trace,song2026eventcot,zheng2026foresee}, separate localization and verification roles~\cite{liu2026videomind}, or temporal anchors~\cite{guo2026tar}.
Others reward it by supervising temporal clues~\cite{li2026timethink}, checking claims against visual evidence~\cite{luo2025when,xia2026ser}, or measuring alignment with event boundaries~\cite{jia2026cave}.
TaRO~\cite{zheng2026temporal} builds reasoning targets from dense captions, and VISD~\cite{lin2026visd} gives a teacher model the verified answer and its evidence as privileged information.
These works share our motivation, but their supervision derives from real videos and their annotations.
PILOT uses a textual simulation as the teacher rather than a model; PILOT derives reasoning targets from it and rewards the answer changes its edits imply.

\begin{figure*}[t]
\centering
\includegraphics[width=\textwidth]{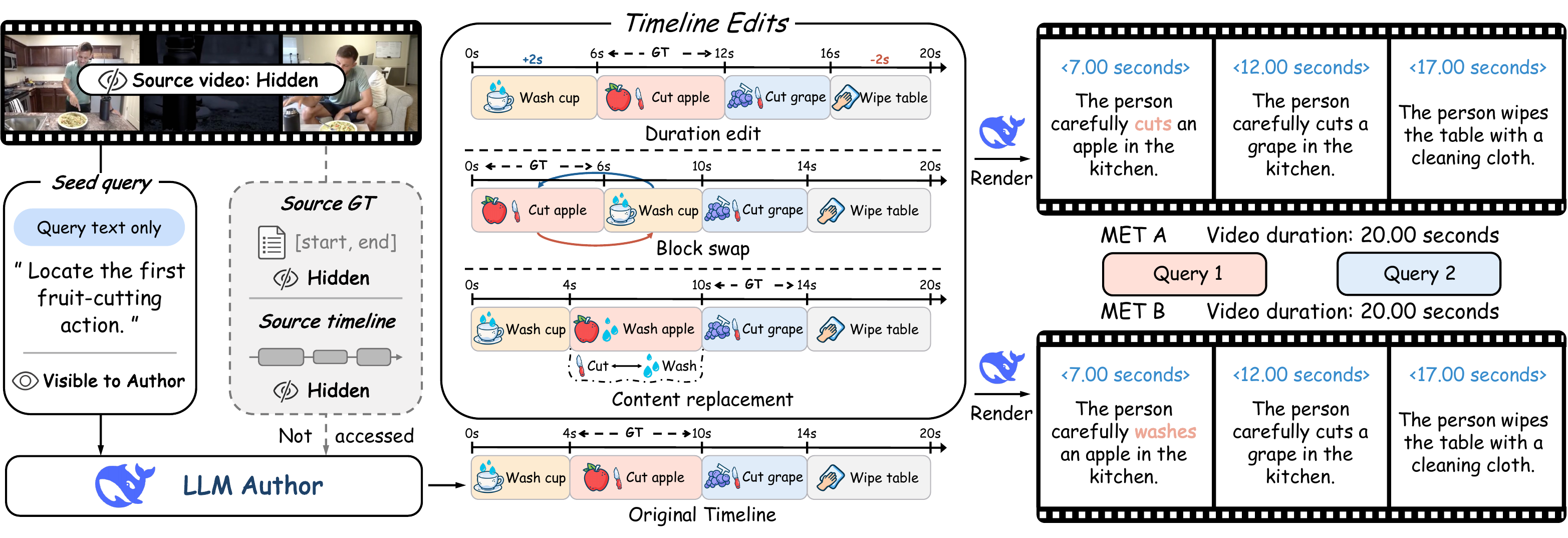}
\caption{Building textual simulations. From seed queries in benchmark training splits, without accessing their videos, an LLM author writes an original timeline with two queries, whose ground-truth moments are computed exactly. A duration edit, block swap, or content replacement yields a paired timeline with known new targets. The two timelines are rendered as a pair of METs of the same duration, which the MLLM sees in place of video.}
\label{fig:tideo}
\end{figure*}

\noindent
\textbf{Learning from text and synthetic data.}
Text can stand in for visual data in training, as for captioning~\cite{li2023decap}, multimodal embeddings~\cite{jiang2024e5}, and video retrieval~\cite{bagad2026adapting}.
TOPA~\cite{li2024topa} generates textual videos to pre-align LLMs with video, T3~\cite{li2025temporal} transfers temporal reasoning from synthetic text to video, and Mishra~\etal~\cite{mishra2026grounding} train a text-only LLM for zero-shot temporal grounding.
Other work synthesizes data with controlled structure~\cite{yamabe2026text,wang2026learning}, edits real videos~\cite{moon2026cva,sethuraman2026vital}, or encodes event relations in temporal logic and entailment trees~\cite{xu2022dont,sanders2024tv}.
These methods use text as more inputs and labels, like our Tideo SFT control; PILOT adds the evidence behind each answer and how it should change.

\section{Method}
\label{sec:method}

\begin{figure*}[t]
\centering
\includegraphics[width=\textwidth]{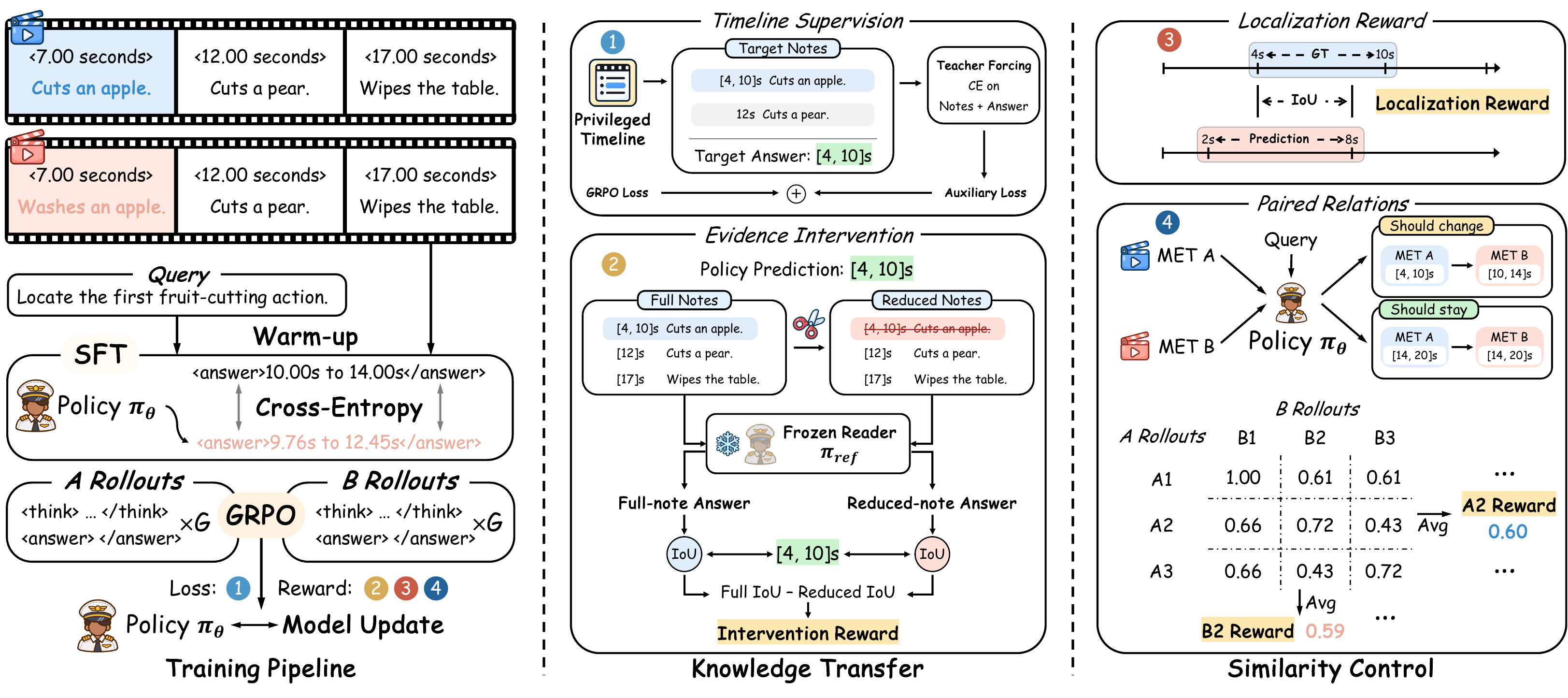}
\caption{\textbf{PILOT training pipeline.} After a cross-entropy warm-up on Tideos, the policy samples rollouts on a pair of METs. Knowledge transfer trains the policy with target notes and answers derived from the privileged timeline through an auxiliary loss \stepc{1}. Evidence intervention \stepc{2} further rewards the policy for writing notes that determine its answer. Similarity control scores each answer with the localization reward \stepc{3} and rewards answer pairs whose change matches the edit \stepc{4}. GRPO optimizes \stepc{2}--\stepc{4} with the auxiliary loss \stepc{1}.}
\label{fig:pipeline}
\end{figure*}

PILOT trains an MLLM on textual simulations, each pairing a timeline written by an LLM author with its Tideo, as shown in Figure~\ref{fig:tideo}.
In the spirit of LUPI~\cite{vapnik2015learning}, the MLLM sees only the Tideo, while the timeline provides privileged supervision through the pipeline in Figure~\ref{fig:pipeline}.

\subsection{Event Timelines and Tideos}
\label{sec:timelines}

A teacher must state which events form each target moment and how it moves under an edit.
Real videos rarely provide either, but both follow directly once the world is written as a timeline and the Tideo rendered from it.

\textbf{Timelines and queries.}
Given a target duration and seed queries from the training splits of ActivityNet Captions~\cite{krishna2017dense}, QVHighlights~\cite{lei2021detecting}, and ReXTime~\cite{chen2024rextime}, without any video or annotated moments, an LLM author writes a fictional world as a timeline with two queries.
Each event has a duration, a short visual description, and a structured action record such as \texttt{cut(person, apple)}, and each query is a condition on these actions, such as the first fruit-cutting action.
A deterministic compiler replays the timeline and returns the exact target moment $\mathbf b_q=(s_q,e_q)$.

\textbf{Edits.}
The author also edits the original timeline $\mathcal T^A$ into $\mathcal T^B$ by a duration edit, a block swap, or a content replacement, each preserving the total duration.
The compiler then gives each query two targets, $\mathbf b_q^A$ and $\mathbf b_q^B$, such as 4--10s and 6--12s for the duration edit.
Each edit must move the target of one query and leave that of the other unchanged, so each \emph{timeline family}---the two timelines with their two queries---is a controlled experiment with a known outcome.

\textbf{Tideos.}
Each timeline is rendered as a Tideo~\cite{li2024topa}, which, like sampled video frames, places each event's sentences at timestamped points that hide its boundaries; the Tideos of $\mathcal T^A$ and $\mathcal T^B$ form a pair of Moment Edit Tideos (METs).
The model input $x^k$, $k\in\{A,B\}$, consists of the Tideo of $\mathcal T^k$, its duration, and a query $q$, while these boundaries, the events that satisfy each query, and how each target changes remain privileged.
The data pass compiler checks and an LLM review; Appendix~\ref{sec:app_data} gives the details.

\subsection{Warm-up and Rollouts}
\label{sec:warmup}

Reinforcement learning samples reasoned answers, called rollouts, per input and rewards each.
Pretrained MLLMs often localize poorly on unfamiliar Tideos, so their rollouts earn little reward.
We therefore warm up the MLLM with answer-only supervised fine-tuning (SFT) to output the target moment, and then train it as the policy $\pi_\theta$, with a frozen copy $\pi_{\mathrm{ref}}$ as both the reference policy and the note reader.

In each rollout, the reasoning takes the form of notes $z$ inside \texttt{<think>} tags, one observation per line, each stamped with a timestamp or time span, followed by an answer $y$ that gives the predicted moment $\hat{\mathbf b}$.
For each query, we sample $G$ rollouts from each of $x^A$ and $x^B$, and denote by $\hat{\mathbf b}_i^k$ the predicted moment of the $i$-th rollout of version $k$.
We omit $q$, $i$, and $k$ when unambiguous.
Let $u=\operatorname{IoU}(\hat{\mathbf b},\mathbf b)$ denote the temporal IoU of a prediction and its target moment $\mathbf b=(s,e)$.
Invalid or truncated answers receive zero reward in every term defined below.

\subsection{Knowledge Transfer through Notes}
\label{sec:transfer}

Knowledge transfer conveys the evidence behind each answer, which moment annotations leave unsupervised.

\textbf{\stepc{1} Timeline supervision.}
From the timeline, we build target notes $z^\star$ in the same format of $z$.
They state the events that satisfy the query with their exact boundaries, plus context at Tideo timestamps: adjacent observations and other occurrences of the same action, as in ``[4, 10]s Cuts an apple. 12s Cuts a pear.'' in Figure~\ref{fig:pipeline}.
With the target answer $y^\star$, the auxiliary loss is
\begin{equation}
\mathcal L_{\mathrm{aux}}
=-\tfrac{\lambda_z}{|z^\star|}\log\pi_\theta(z^\star\mid x)
-\tfrac{\lambda_y}{|y^\star|}\log\pi_\theta(y^\star\mid x,z^\star),
\label{eq:aux}
\end{equation}
where $|\cdot|$ counts tokens, so each term is normalized by its length, and $\lambda_z,\lambda_y\geq0$ weight the two terms.

\textbf{\stepc{2} Evidence intervention.}
Imitating $z^\star$ does not ensure that the answer relies on the policy's own notes $z$.
We therefore remove the notes inside the predicted moment and check whether the answer can still be recovered.
Let $z^{-}$ be $z$ without the lines that overlap $\hat{\mathbf b}$, and let $\tilde{\mathbf b}$ and $\tilde{\mathbf b}^{-}$ be the moments that the reader $\pi_{\mathrm{ref}}$ predicts from the query and $z$ or $z^{-}$ alone, without the Tideo.
The intervention reward is
\begin{equation}
r_{\mathrm{int}}
=
u\left[
\operatorname{IoU}(\tilde{\mathbf b},\hat{\mathbf b})
-
\operatorname{IoU}(\tilde{\mathbf b}^{-},\hat{\mathbf b})
\right].
\label{eq:intervention}
\end{equation}
It is high when the full notes lead the reader to the policy's prediction and the reduced notes do not, and the factor $u$ scales it by accuracy.

\begin{table*}[t]
\centering
\caption{Comparison on ActivityNet Captions, QVHighlights, and ReXTime. Each backbone is followed by two variants, both trained only on Tideos, without any video, and evaluated on real videos: Tideo SFT uses Tideos as data with answer-only supervision, and PILOT adds the privileged objectives. For methods not used as backbones (top block), results on ActivityNet Captions and QVHighlights are taken from published work; all other results are reproduced by us under the same protocol. Subscripts give the change over the backbone, and -- marks results not reported in published work.}
\label{tab:main}
\footnotesize
\setlength{\tabcolsep}{2.8pt}
\settowidth{\numw}{00.0}\settowidth{\gainw}{\textsubscript{00.0}}
\renewcommand{\gain}[1]{\global\gainsettrue\egroup\makebox[\gainw][l]{\textsubscript{\color{ForestGreen}#1}}}
\renewcommand{\loss}[1]{\global\gainsettrue\egroup\makebox[\gainw][l]{\textsubscript{\color{BrickRed}$-$#1}}}
\newcolumntype{N}{>{\global\gainsetfalse\hbox to \numw\bgroup\hfil}c<{\ifgainset\else\egroup\hskip\gainw\fi}}
\begin{tabular}{l c NNNN NNNN NNNN}
\toprule
& & \multicolumn{4}{c}{ActivityNet Captions~\cite{krishna2017dense}} & \multicolumn{4}{c}{QVHighlights~\cite{lei2021detecting}} & \multicolumn{4}{c}{ReXTime~\cite{chen2024rextime}} \\
\cmidrule(lr){3-6}\cmidrule(lr){7-10}\cmidrule(lr){11-14}
Models & Size & \multicolumn{1}{c}{R1@0.3} & \multicolumn{1}{c}{R1@0.5} & \multicolumn{1}{c}{R1@0.7} & \multicolumn{1}{c}{mIoU} & \multicolumn{1}{c}{R1@0.3} & \multicolumn{1}{c}{R1@0.5} & \multicolumn{1}{c}{R1@0.7} & \multicolumn{1}{c}{mIoU} & \multicolumn{1}{c}{R1@0.3} & \multicolumn{1}{c}{R1@0.5} & \multicolumn{1}{c}{R1@0.7} & \multicolumn{1}{c}{mIoU} \\
\midrule
TimeChat~\cite{ren2024timechat} & 7B & 36.2 & 20.2 & 9.5 & -- & -- & 8.3 & 4.3 & 14.3 & 13.5 & 7.9 & 4.0 & 9.9 \\
HawkEye~\cite{wang2024hawkeye} & 7B & 49.1 & 29.3 & 10.7 & 32.7 & -- & -- & -- & -- & 16.0 & 7.4 & 2.9 & 12.9 \\
VTimeLLM~\cite{huang2024vtimellm} & 7B & 44.0 & 27.8 & 14.3 & 30.4 & -- & 26.1 & 11.1 & -- & 24.7 & 14.6 & 7.3 & 20.0 \\
TimeSuite~\cite{zeng2025timesuite} & 7B & -- & 16.6 & 9.3 & 22.0 & -- & 12.3 & 9.2 & 21.3 & 27.9 & 21.2 & 13.6 & 22.4 \\
UniTime~\cite{li2025universal} & 7B & 39.9 & 22.8 & 14.1 & 27.3 & -- & 41.0 & 31.5 & 43.7 & 30.7 & 22.7 & 15.4 & 24.7 \\
VideoChat-R1.5~\cite{yan2025videochat} & 7B & 52.4 & 32.3 & 16.8 & 35.5 & 71.4 & 55.8 & 38.4 & 52.7 & 37.0 & 26.7 & 17.5 & 29.2 \\
Qwen3-VL-Thinking~\cite{bai2025qwen3vl} & 8B & 44.0 & 30.5 & 19.2 & -- & 69.4 & 56.3 & 42.7 & -- & 31.9 & 24.3 & 18.6 & 26.2 \\
\midrule
Qwen2.5-VL-Instruct~\cite{bai2025qwen25vl} & 3B & 31.8 & 20.0 & 12.1 & 24.0 & 22.3 & 13.6 & 7.0 & 17.1 & 16.8 & 11.4 & 7.0 & 14.3 \\
\rowcolor{sftrow}\quad +Tideo SFT & 3B & 41.5\gain{9.7} & 26.0\gain{6.0} & 14.8\gain{2.7} & 29.8\gain{5.8} & 29.0\gain{6.7} & 17.5\gain{3.9} & 9.6\gain{2.6} & 21.7\gain{4.6} & 30.2\gain{13.4} & 20.6\gain{9.2} & 13.3\gain{6.3} & 23.7\gain{9.4} \\
\rowcolor{pilotrow}\quad +PILOT & 3B & 44.5\gain{12.7} & 27.7\gain{7.7} & 15.8\gain{3.7} & 31.6\gain{7.6} & 32.2\gain{9.9} & 20.1\gain{6.5} & 10.0\gain{3.0} & 23.3\gain{6.2} & 36.6\gain{19.8} & 24.1\gain{12.7} & 15.3\gain{8.3} & 27.7\gain{13.4} \\
Time-R1~\cite{wang2025time} & 3B & 51.1 & 29.7 & 13.4 & 33.7 & 51.6 & 28.1 & 10.3 & 33.6 & 25.6 & 12.2 & 4.6 & 18.4 \\
\rowcolor{sftrow}\quad +Tideo SFT & 3B & 54.6\gain{3.5} & 34.0\gain{4.3} & 16.3\gain{2.9} & 36.5\gain{2.8} & 55.0\gain{3.4} & 29.4\gain{1.3} & 12.8\gain{2.5} & 36.0\gain{2.4} & 32.6\gain{7.0} & 17.8\gain{5.6} & 8.4\gain{3.8} & 23.3\gain{4.9} \\
\rowcolor{pilotrow}\quad +PILOT & 3B & 55.4\gain{4.3} & 34.5\gain{4.8} & 16.8\gain{3.4} & 36.9\gain{3.2} & 53.0\gain{1.4} & 28.4\gain{0.3} & 12.5\gain{2.2} & 34.7\gain{1.1} & 34.0\gain{8.4} & 20.9\gain{8.7} & 10.4\gain{5.8} & 25.4\gain{7.0} \\
TaRO~\cite{zheng2026temporal} & 3B & 51.8 & 31.8 & 14.1 & 34.4 & 63.0 & 41.1 & 19.0 & 41.8 & 30.6 & 18.1 & 7.1 & 22.2 \\
\rowcolor{sftrow}\quad +Tideo SFT & 3B & 56.9\gain{5.1} & 37.2\gain{5.4} & 17.7\gain{3.6} & 38.0\gain{3.6} & 67.9\gain{4.9} & 46.4\gain{5.3} & 23.9\gain{4.9} & 45.7\gain{3.9} & 36.3\gain{5.7} & 20.5\gain{2.4} & 9.2\gain{2.1} & 25.2\gain{3.0} \\
\rowcolor{pilotrow}\quad +PILOT & 3B & 57.8\gain{6.0} & 39.0\gain{7.2} & 19.7\gain{5.6} & 39.3\gain{4.9} & 75.5\gain{12.5} & 54.0\gain{12.9} & 28.5\gain{9.5} & 50.1\gain{8.3} & 40.9\gain{10.3} & 25.4\gain{7.3} & 12.6\gain{5.5} & 28.6\gain{6.4} \\
\midrule
Qwen2.5-VL-Instruct~\cite{bai2025qwen25vl} & 7B & 35.9 & 23.3 & 14.2 & 27.3 & 37.9 & 23.4 & 15.9 & 30.5 & 25.4 & 19.4 & 12.9 & 21.7 \\
\rowcolor{sftrow}\quad +Tideo SFT & 7B & 49.6\gain{13.7} & 33.0\gain{9.7} & 19.1\gain{4.9} & 35.7\gain{8.4} & 56.6\gain{18.7} & 38.4\gain{15.0} & 25.3\gain{9.4} & 41.8\gain{11.3} & 34.2\gain{8.8} & 24.3\gain{4.9} & 16.3\gain{3.4} & 27.3\gain{5.6} \\
\rowcolor{pilotrow}\quad +PILOT & 7B & 56.2\gain{20.3} & 38.4\gain{15.1} & 22.4\gain{8.2} & 40.1\gain{12.8} & 63.8\gain{25.9} & 45.4\gain{22.0} & 29.9\gain{14.0} & 46.5\gain{16.0} & 42.4\gain{17.0} & 30.7\gain{11.3} & 20.3\gain{7.4} & 32.6\gain{10.9} \\
Time-R1~\cite{wang2025time} & 7B & 52.8 & 36.0 & 21.3 & 37.4 & 78.6 & 63.3 & 43.2 & 57.5 & 43.4 & 29.6 & 18.8 & 32.3 \\
\rowcolor{sftrow}\quad +Tideo SFT & 7B & 56.2\gain{3.4} & 38.1\gain{2.1} & 21.5\gain{0.2} & 39.5\gain{2.1} & 78.1\loss{0.5} & 60.0\loss{3.3} & 38.2\loss{5.0} & 55.2\loss{2.3} & 46.5\gain{3.1} & 33.8\gain{4.2} & 20.9\gain{2.1} & 35.3\gain{3.0} \\
\rowcolor{pilotrow}\quad +PILOT & 7B & 60.1\gain{7.3} & 41.6\gain{5.6} & 24.0\gain{2.7} & 42.3\gain{4.9} & 79.9\gain{1.3} & 62.1\loss{1.2} & 40.4\loss{2.8} & 57.0\loss{0.5} & 48.8\gain{5.4} & 33.3\gain{3.7} & 22.0\gain{3.2} & 36.7\gain{4.4} \\
TaRO~\cite{zheng2026temporal} & 7B & 60.2 & 39.6 & 20.1 & 40.7 & 81.9 & 68.6 & 47.8 & 60.6 & 33.9 & 22.2 & 10.4 & 24.5 \\
\rowcolor{sftrow}\quad +Tideo SFT & 7B & 62.8\gain{2.6} & 43.2\gain{3.6} & 23.4\gain{3.3} & 42.9\gain{2.2} & 83.1\gain{1.2} & 69.9\gain{1.3} & 50.3\gain{2.5} & 61.7\gain{1.1} & 38.3\gain{4.4} & 26.9\gain{4.7} & 14.0\gain{3.6} & 28.1\gain{3.6} \\
\rowcolor{pilotrow}\quad +PILOT & 7B & 64.8\gain{4.6} & 45.5\gain{5.9} & 24.9\gain{4.8} & 44.6\gain{3.9} & 84.5\gain{2.6} & 71.0\gain{2.4} & 50.7\gain{2.9} & 62.9\gain{2.3} & 42.5\gain{8.6} & 29.3\gain{7.1} & 17.1\gain{6.7} & 31.2\gain{6.7} \\
\midrule
Qwen3-VL-Instruct~\cite{bai2025qwen3vl} & 8B & 53.1 & 37.0 & 24.2 & 39.6 & 68.4 & 55.7 & 42.7 & 53.4 & 36.9 & 30.4 & 22.6 & 31.0 \\
\rowcolor{sftrow}\quad +Tideo SFT & 8B & 57.9\gain{4.8} & 41.1\gain{4.1} & 26.3\gain{2.1} & 42.4\gain{2.8} & 70.7\gain{2.3} & 58.1\gain{2.4} & 44.5\gain{1.8} & 54.9\gain{1.5} & 44.3\gain{7.4} & 34.2\gain{3.8} & 24.3\gain{1.7} & 34.9\gain{3.9} \\
\rowcolor{pilotrow}\quad +PILOT & 8B & 61.0\gain{7.9} & 43.8\gain{6.8} & 27.9\gain{3.7} & 44.4\gain{4.8} & 74.5\gain{6.1} & 61.5\gain{5.8} & 47.0\gain{4.3} & 57.7\gain{4.3} & 48.3\gain{11.4} & 36.9\gain{6.5} & 26.2\gain{3.6} & 37.4\gain{6.4} \\
TaRO~\cite{zheng2026temporal} & 8B & 59.4 & 40.2 & 23.7 & 41.9 & 81.2 & 67.4 & 50.5 & 62.1 & 37.6 & 26.6 & 15.3 & 28.5 \\
\rowcolor{sftrow}\quad +Tideo SFT & 8B & 62.8\gain{3.4} & 44.6\gain{4.4} & 27.8\gain{4.1} & 45.0\gain{3.1} & 83.4\gain{2.2} & 69.9\gain{2.5} & 52.8\gain{2.3} & 63.8\gain{1.7} & 43.9\gain{6.3} & 33.7\gain{7.1} & 21.8\gain{6.5} & 33.9\gain{5.4} \\
\rowcolor{pilotrow}\quad +PILOT & 8B & 64.8\gain{5.4} & 46.5\gain{6.3} & 28.7\gain{5.0} & 46.3\gain{4.4} & 84.3\gain{3.1} & 70.8\gain{3.4} & 53.6\gain{3.1} & 64.5\gain{2.4} & 46.8\gain{9.2} & 37.4\gain{10.8} & 23.8\gain{8.5} & 36.5\gain{8.0} \\
\bottomrule
\end{tabular}
\end{table*}

\subsection{Similarity Control through Paired Edits}
\label{sec:similarity}

Similarity control uses privileged relations between examples: the timelines state how each target changes from one MET to the other.
Comparing answers is meaningful only when each is accurate, so we score answers, then pairs.

\textbf{\stepc{3} Localization reward.}
IoU is zero for every non-overlapping prediction and cannot tell a near miss from a distant one, so we add a term decaying with endpoint error:
\begin{equation}
r_{\mathrm{loc}}
=
u+\eta
\left(1+\frac{\|\hat{\mathbf b}-\mathbf b\|_1}{2\max(1,\,e-s)}\right)^{-1},
\label{eq:local}
\end{equation}
where $\eta\geq0$ weights the distance term and $\|\cdot\|_1$ sums the absolute start and end errors in seconds.

\textbf{\stepc{4} Paired relations.}
Let $\Delta\mathbf b_q=\mathbf b_q^B-\mathbf b_q^A$ be the target change implied by the edit.
For rollout $i$ of $x^A$ and rollout $j$ of $x^B$, the pair score is
\begin{equation}
H_{ij}
=
c_i^A c_j^B
\left(1+\frac{\bigl\|(\hat{\mathbf b}_j^B-\hat{\mathbf b}_i^A)-\Delta\mathbf b_q\bigr\|_1}{2\tau}\right)^{-1},
\label{eq:pairscore}
\end{equation}
where $c_i^k=r_{\mathrm{loc},i}^k/(1+\eta)\in[0,1]$ is the normalized localization reward and $\tau=\max\bigl(1,\tfrac14\max(e_q^A-s_q^A,\,e_q^B-s_q^B)\bigr)$ scales the tolerance with the target lengths.
The weights $c$ down-weight inaccurate pairs, and the last factor rewards a predicted change close to $\Delta\mathbf b_q$, including no change when $\Delta\mathbf b_q=\mathbf 0$.
The pair reward $r_{\mathrm{pair},i}^A$ averages $H_{ij}$ over all $G$ rollouts of $x^B$, and $r_{\mathrm{pair},j}^B$ is defined symmetrically, averaging $H_{ij}$ over the $G$ rollouts of $x^A$.

\subsection{Optimization and Inference}
\label{sec:optimization}

The total reward of a rollout is $R=r_{\mathrm{loc}}+\alpha_{\mathrm{int}}r_{\mathrm{int}}+\alpha_{\mathrm{pair}}r_{\mathrm{pair}}$ with weights $\alpha\geq0$.
We optimize it with group relative policy optimization (GRPO)~\cite{shao2024deepseekmath}, which normalizes rewards within the $G$ rollouts of each input and applies a KL penalty toward $\pi_{\mathrm{ref}}$, and add $\mathcal L_{\mathrm{aux}}$ to its loss.
Only low-rank adaptation (LoRA) weights~\cite{hu2022lora} of the language backbone are trained.
At test time, the policy reads a real video and a query and gives an answer, after writing notes if its prompt asks for reasoning.

\section{Experiments}
\label{sec:experiments}

\subsection{Experimental Setup}
\label{sec:setup}

\textbf{Benchmarks and metrics.}
We evaluate on the val\_1 split of ActivityNet Captions~\cite{krishna2017dense}, as divided by TaRO~\cite{zheng2026temporal}, the validation splits of QVHighlights~\cite{lei2021detecting}, and ReXTime~\cite{chen2024rextime}, with 15{,}933, 1{,}550, and 921 queries, respectively.
ReXTime defines each moment relative to another event and thus targets relational queries.
We report R1@$m$, the fraction of queries whose prediction reaches an IoU of $m\in\{0.3,0.5,0.7\}$, and mIoU, taking the maximum IoU over multiple ground-truth moments when a query has several.

\noindent
\textbf{Backbones.}
We apply PILOT to general-purpose MLLMs, Qwen2.5-VL-3B/7B-Instruct~\cite{bai2025qwen25vl} and Qwen3-VL-8B-Instruct~\cite{bai2025qwen3vl}, and to the dedicated reasoning-based moment retrieval models Time-R1-3B/7B~\cite{wang2025time} and TaRO-3B/7B/8B~\cite{zheng2026temporal}.
Ablations use TaRO-3B on ReXTime unless stated otherwise.

\noindent
\textbf{Training data and protocol.}
The full set contains 1{,}500 timeline families, giving 1{,}500 MET pairs and 6{,}000 model inputs, written from the text of seed queries in the benchmarks' training splits.
PILOT uses no video from any split; the LLM author, DeepSeek-V4.1-Flash, reads only training-split text and lengths, and every target is compiled from the written timeline.
Within each comparison, models share the backbone, warm-up, data, training budget, and output budget.
We fix one configuration before the experiments, without tuning on the evaluation splits.
Appendix~\ref{sec:implementation} gives the hyperparameters, training schedules, and other details, and Appendix~\ref{sec:app_prompt_text} lists the prompts used at every stage.

\subsection{Overall Performance}
\label{sec:overall}

\textit{Is privileged supervision needed, or do Tideos suffice as data?}
In Table~\ref{tab:main}, Tideo SFT is the answer-only warm-up of Sec.~\ref{sec:warmup}, which, like text-based methods~\cite{li2024topa,li2025temporal,mishra2026grounding}, uses Tideos only as data and serves as a control with the same data, format, and backbone; PILOT adds the privileged objectives of Secs.~\ref{sec:transfer}--\ref{sec:similarity}.
Averaged over all backbones and benchmarks, PILOT raises mIoU by 6.2 points, 3.9 from Tideo SFT and 2.3 from the privileged objectives; the only drops occur for Time-R1-7B on QVHighlights.
Against this control, the privileged objectives improve mIoU for every backbone except Time-R1-3B on QVHighlights.
Their share of the improvement grows where relations matter: for dedicated models on ReXTime they add 2.5 of the 6.5-point gain, and for TaRO-7B and TaRO-8B their gain there is about three times that on QVHighlights.
Gains also hold at R1@0.7, so PILOT sharpens boundaries, not only coarse localization.

\textit{Do models already trained for moment retrieval still benefit?}
General-purpose MLLMs gain the most, up to 16.0 mIoU for Qwen2.5-VL-7B on QVHighlights, while dedicated models gain less and mostly on the relational queries of ReXTime.
There, five PILOT models surpass the strongest other method, VideoChat-R1.5, in mIoU, against two backbones before training, and TaRO-7B with PILOT surpasses the larger TaRO-8B in every entry.
Against Time-R1-7B and TaRO-7B, which are post-trained on real videos, Qwen2.5-VL-7B with PILOT is on par or ahead on ActivityNet Captions and ReXTime but behind on QVHighlights, suggesting that written worlds teach event relations rather than benchmark-specific visual cues.
Appendix~\ref{sec:app_charades} further evaluates on Charades-STA: general-purpose MLLMs still gain, while TaRO models, already strong there, stay close to their starting scores.

\textit{Why does Time-R1 gain less on QVHighlights?}
For Time-R1-7B, the drop below the backbone arises in Tideo SFT, whose answer-only supervision loosens the link between notes and answers; the privileged objectives recover most of it by restoring this link.
For Time-R1-3B, PILOT falls below Tideo SFT, likely because most of the backbone's notes only restate the answer, leaving knowledge transfer little evidence to supervise.
These cases, analyzed in Appendix~\ref{sec:app_backbones}, suggest that privileged supervision helps most when the notes carry evidence beyond the answer.

\begin{table}[t]
\centering
\caption{Training properties and cost. Costs are measured from the same Qwen2.5-VL-3B checkpoint on the same GPU, and training time is estimated.}
\label{tab:cost}
\footnotesize
\setlength{\tabcolsep}{3.7pt}
\begin{tabular}{l cccc}
\toprule
Method & VideoChat-R1.5 & Time-R1 & TaRO & \cellcolor{pilotrow}PILOT \\
\midrule
\multicolumn{5}{l}{\textit{Properties}} \\
Video-free post-training & \nmark & \nmark & \nmark & \cellcolor{pilotrow}\ymark \\
No video annotation & \nmark & \ymark & \nmark & \cellcolor{pilotrow}\ymark \\
Single-pass inference & \nmark & \ymark & \ymark & \cellcolor{pilotrow}\ymark \\
\midrule
\multicolumn{5}{l}{\textit{Cost on the same GPU}} \\
Input tokens & 2{,}985 & 2{,}942 & 2{,}942 & \cellcolor{pilotrow}\textbf{315} \\
Step time (s) & 30.5 & 46.9 & 52.5 & \cellcolor{pilotrow}\textbf{21.1} \\
Peak memory (GiB) & 13.8 & 13.8 & 13.8 & \cellcolor{pilotrow}\textbf{11.3} \\
Training time (h) & 339 & 81.4 & 36.5 & \cellcolor{pilotrow}\textbf{17.8} \\
\bottomrule
\end{tabular}
\end{table}

\textit{Is training without real videos more efficient?}
As Table~\ref{tab:cost} shows, the other methods train on real videos, and VideoChat-R1.5 and TaRO also need extra annotation such as dense captions.
Counting PILOT's extra work on both timelines and the reader, a Tideo needs about a tenth of the tokens of a real video, so PILOT has the fastest step and about half the training time of TaRO; Appendix~\ref{sec:app_baselines} describes the measurement.

\subsection{Ablation Studies}
\label{sec:ablation}

\begin{table}[t]
\centering
\caption{Component ablation on ReXTime, with TaRO-3B as the backbone. T: timeline supervision \stepc{1}; I: evidence intervention \stepc{2}; P: paired relations \stepc{4}. The localization reward \stepc{3} is always used.}
\label{tab:ablation}
\small
\setlength{\tabcolsep}{4.5pt}
\begin{tabular}{ccc cccc}
\toprule
T & I & P & R1@0.3 & R1@0.5 & R1@0.7 & mIoU \\
\midrule
 &  &  & 36.4 & 21.8 & 8.9 & 25.6 \\
\checkmark &  &  & 38.4 & 23.9 & 11.9 & 26.9 \\
 & \checkmark &  & 36.5 & 20.7 & 8.8 & 25.4 \\
 &  & \checkmark & 37.7 & 21.9 & 9.6 & 26.1 \\
\checkmark & \checkmark &  & 40.6 & 25.0 & 10.7 & 27.9 \\
\checkmark &  & \checkmark & 40.5 & 24.0 & 12.2 & 28.1 \\
 & \checkmark & \checkmark & 37.2 & 21.9 & 9.5 & 25.7 \\
\rowcolor{pilotrow}\checkmark & \checkmark & \checkmark & \textbf{40.9} & \textbf{25.4} & \textbf{12.6} & \textbf{28.6} \\
\bottomrule
\end{tabular}
\end{table}

\textit{Does each objective help on its own?}
Table~\ref{tab:ablation} varies timeline supervision and evidence intervention, which implement knowledge transfer, and paired relations, which implement similarity control.
Timeline supervision gives most of the gain in R1@0.5 and R1@0.7, and the other two add complementary gains, largest in R1@0.3 and mIoU; on QVHighlights, with few relational queries, timeline supervision gives nearly all of the mIoU gain; Appendix~\ref{sec:app_ablation_qvh} gives the details.
Its R1@0.7 gain likely comes from the exact boundaries in the target notes, and in R1@0.5 every configuration with timeline supervision beats every configuration without it.
Evidence intervention depends on timeline supervision: without it, evidence intervention lowers R1@0.5, likely because rewards from unsupervised notes are noisy; once timeline supervision improves the notes, evidence intervention raises R1@0.3, R1@0.5, and mIoU.

\textit{Are both training stages needed?}
Table~\ref{tab:stage_data}(a) shows that privileged information helps in either form: imitating target notes in a second SFT stage adds 1.9 mIoU over answer-only SFT, and already matches full GRPO in R1@0.7, as the notes contain the boundaries. The rewards add mainly R1@0.3, that is, selecting the right moment.
Without the warm-up, GRPO trails the full model in every metric and only matches the warm-up in mIoU, as rollouts earn little reward from a model that never read a Tideo.

\begin{table}[t]
\centering
\caption{Training stages and edited worlds on ReXTime, with TaRO-3B as the backbone. (a) Timeline SFT imitates target notes and answers; full GRPO uses all rewards and $\mathcal L_{\mathrm{aux}}$. (b) METs of $\mathcal T^B$ as plain data, without privileged objectives, and in the full model, which uses all of them.}
\label{tab:stage_data}
\footnotesize
\setlength{\tabcolsep}{2.6pt}
\begin{tabular}{l l c cccc}
\toprule
\multicolumn{7}{l}{\textit{(a) Training stages}} \\
Stage 1 & \multicolumn{2}{l}{Stage 2} & R1@0.3 & R1@0.5 & R1@0.7 & mIoU \\
\midrule
Answer SFT & \multicolumn{2}{l}{--} & 36.3 & 20.5 & 9.2 & 25.2 \\
Answer SFT & \multicolumn{2}{l}{Timeline SFT} & 37.5 & 23.8 & 12.6 & 27.1 \\
-- & \multicolumn{2}{l}{Full GRPO} & 34.5 & 22.2 & 9.9 & 25.2 \\
\rowcolor{pilotrow}Answer SFT & \multicolumn{2}{l}{Full GRPO} & 40.9 & 25.4 & 12.6 & 28.6 \\
\midrule
\multicolumn{7}{l}{\textit{(b) Edited worlds}} \\
\multicolumn{2}{l}{Training data} & Objectives & R1@0.3 & R1@0.5 & R1@0.7 & mIoU \\
\midrule
\multicolumn{2}{l}{$\mathcal T^A$} & \ding{55} & 36.4 & 20.4 & 8.8 & 25.0 \\
\multicolumn{2}{l}{$\mathcal T^A{+}\mathcal T^B$} & \ding{55} & 36.4 & 21.8 & 8.9 & 25.6 \\
\rowcolor{pilotrow}\multicolumn{2}{l}{$\mathcal T^A{+}\mathcal T^B$} & \ding{51} & 40.9 & 25.4 & 12.6 & 28.6 \\
\bottomrule
\end{tabular}
\end{table}

\textit{Do paired relations help only by adding edited worlds?}
Paired relations raise R1@0.3 and mIoU in every combination but help R1@0.7 less, suggesting that the reward improves moment selection and understanding of how the moment moves, not boundary precision.
Table~\ref{tab:stage_data}(b) separates this reward from its extra data: used as plain examples, the METs of $\mathcal T^B$ raise R1@0.5 but leave R1@0.3 unchanged, whereas paired relations on the same data raise R1@0.3 and mIoU.
These gains thus appear to come mainly from stating how the answer should change, not from more data.

\begin{figure}[t]
\centering
\includegraphics[width=\linewidth]{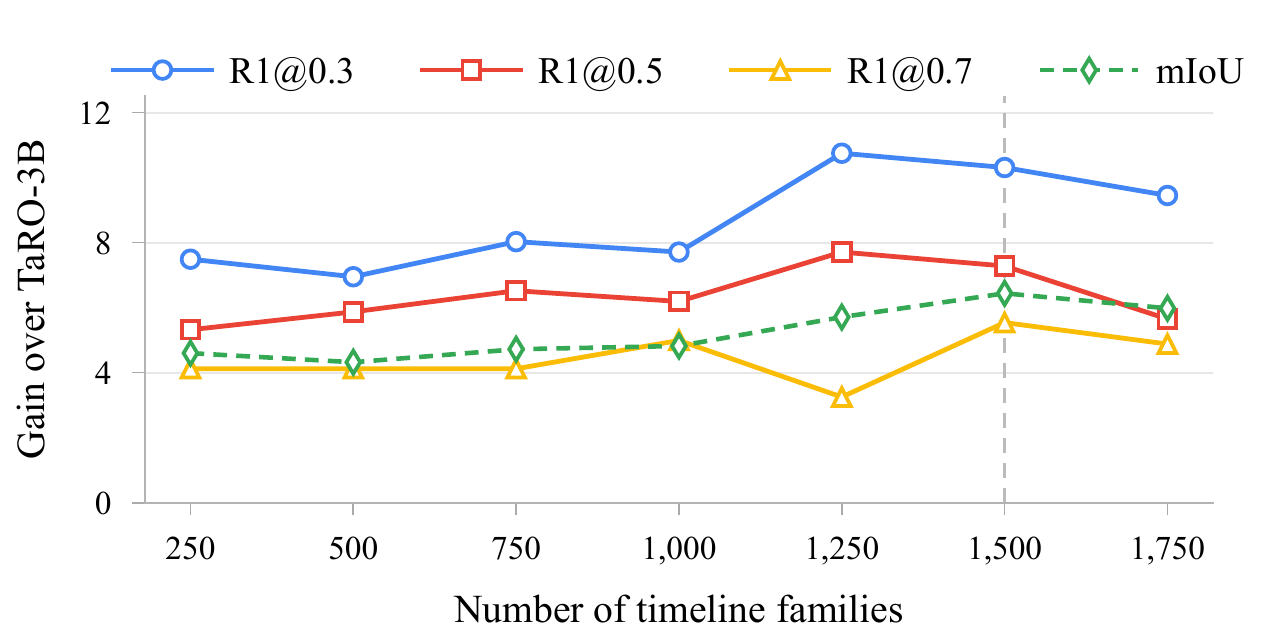}
\caption{GRPO data scale on ReXTime with TaRO-3B, after the SFT warm-up on the full set and with one GRPO pass over each set. The y-axis gives the absolute gain over the backbone in points. The dashed line marks our full set of 1{,}500 families; the 1{,}750 point adds 250 families from the same pipeline, and smaller sets are nested subsets with the same per-benchmark seed ratio.}
\label{fig:scale}
\end{figure}

\textit{How many written worlds does GRPO need?}
All scales in Figure~\ref{fig:scale} share one SFT warm-up on the full set and make a single GRPO pass over their families, so GRPO steps grow with the scale and differences mainly reflect the GRPO stage.
Only 250 families, with one sixth of the steps, already improve on SFT in every metric, by 40--60\% of what the full set adds.
This added gain changes little up to 1{,}000 families, peaks at 1{,}250 to 1{,}500, and dips slightly at 1{,}750.
GRPO thus needs only a modest number of worlds.

\subsection{Reliance on Reasoning}
\label{sec:reliance}

We test on real videos whether privileged supervision makes answers depend on the model's own notes.

\begin{table}[t]
\centering
\caption{Supervision content and reliance on notes on ReXTime, with TaRO-3B as the backbone. Each entry gives the score with notes and, in parentheses, its change when the notes are removed at test time. A drop suggests that the answer depends on the notes. All rows use paired relations; I: evidence intervention.}
\label{tab:reliance}
\footnotesize
\setlength{\tabcolsep}{2.2pt}
\begin{tabular}{l c cccc}
\toprule
Supervision & I & R1@0.3 & R1@0.5 & R1@0.7 & mIoU \\
\midrule
Answer only &  & 39.1\,($-1.5$) & 23.8\,($-0.2$) & 10.5\,($+0.9$) & 27.0\,($-0.6$) \\
Coarse notes &  & 38.9\,($-0.3$) & 24.3\,($+2.2$) & 10.4\,($+2.0$) & 26.9\,($+0.2$) \\
Exact notes &  & 40.5\,($-1.9$) & 24.0\,($+1.4$) & 12.2\,($+1.3$) & 28.1\,($-0.2$) \\
\rowcolor{pilotrow}Exact notes & \checkmark & 40.9\,($\mathbf{-4.0}$) & 25.4\,($\mathbf{-1.7}$) & 12.6\,($\mathbf{-2.0}$) & 28.6\,($\mathbf{-3.5}$) \\
\bottomrule
\end{tabular}
\end{table}

\textit{Does supervising the notes make answers use them?}
Table~\ref{tab:reliance} varies what the auxiliary loss supervises: \textit{Answer only} supervises just the answer, \textit{Exact notes} adds the target notes $z^\star$, and \textit{Coarse notes} rounds their timestamps to 2 seconds, isolating the value of exact boundaries.
To remove the notes at test time, we close the reasoning immediately, keeping the video, query, and template, and count invalid outputs as failures.
Without evidence intervention, removing notes changes R1@0.3 and mIoU little and even raises R1@0.5 and R1@0.7 in the note-supervised models, suggesting that better notes alone may not make the answer use them.
Even without test-time notes, exact-note supervision outperforms answer-only supervision in every metric, suggesting that supervising the reasoning in training benefits the policy itself.
Evidence intervention then appears to add this dependence: removing the notes of the full model lowers every metric, and with notes it reaches the highest R1@0.3 and mIoU.
At stricter thresholds, however, variants without notes match or exceed it, so exact boundaries appear to help mainly during training, while test-time notes help select the moment.

\begin{figure}[t]
\centering
\includegraphics[width=\linewidth]{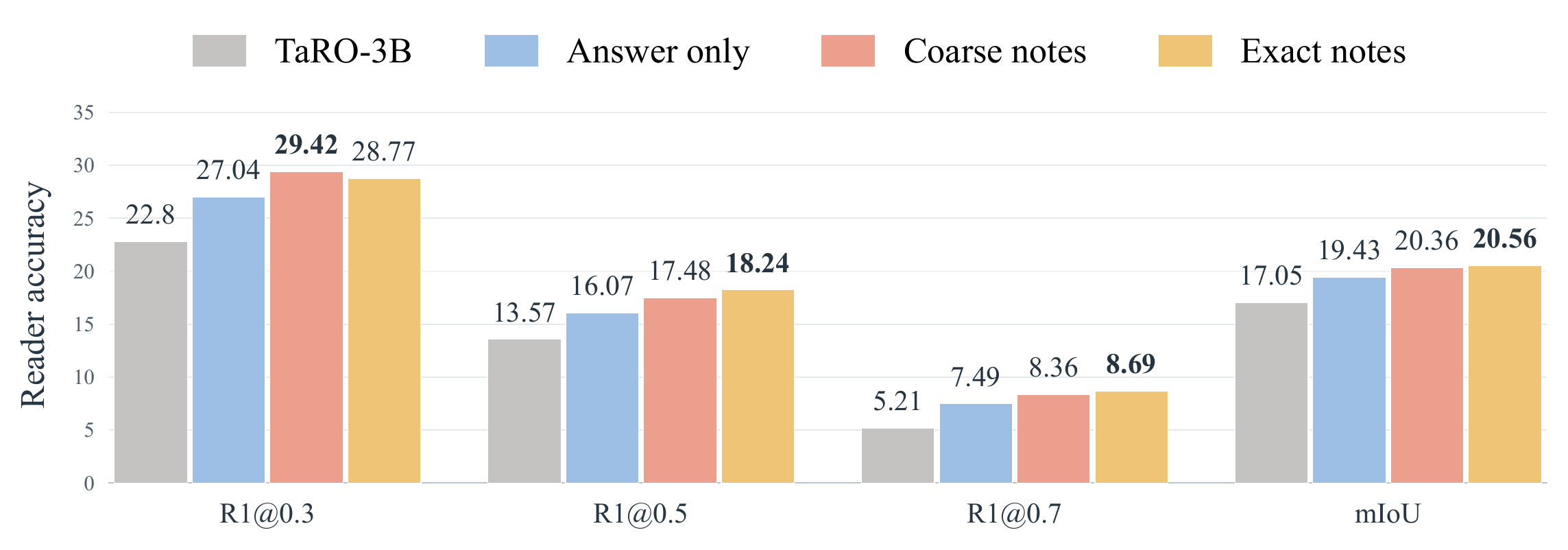}
\caption{Localization from the notes alone on ReXTime, with TaRO-3B as the backbone. An external reader, DeepSeek-V4.1-Flash, sees the query and a model's notes but not the video, and predicts the moment. The models use answer-only, coarse-note, or exact-note supervision, all without evidence intervention.}
\label{fig:reader}
\end{figure}

\textit{Do the notes alone point to the moment?}
An external reader, DeepSeek-V4.1-Flash, predicts the moment from only the query and a model's notes, so it succeeds only if the notes record when the relevant events happen.
Figure~\ref{fig:reader} shows that the reader localizes better from every variant's notes than from TaRO-3B's, and in R1@0.5, R1@0.7, and mIoU it improves further as the notes are supervised more fully.
This suggests that timeline supervision improves the notes written on real videos.
Appendices~\ref{sec:app_swap} and~\ref{sec:app_notes} give further analyses of these notes.

\subsection{Qualitative Analysis}
\label{sec:qualitative}

\begin{figure}[t]
\centering
\includegraphics[width=\linewidth]{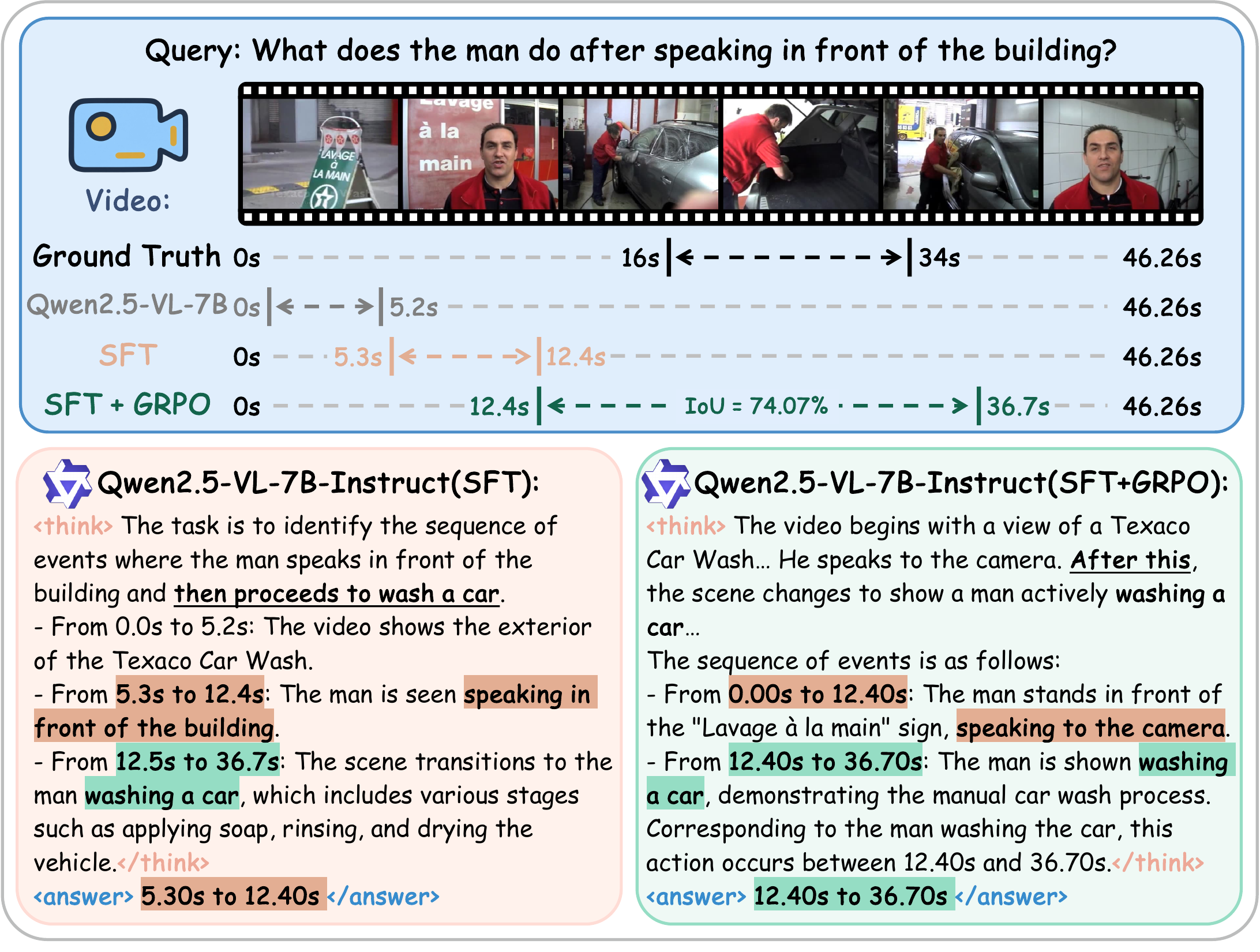}
\caption{Training stages on a real video from ReXTime. After SFT, the notes contain the queried event but the answer returns the anchor; after GRPO, the answer follows the notes. Notes are abridged.}
\label{fig:grpo}
\end{figure}

\textit{What does privileged supervision add to the notes learned in SFT?}
Figure~\ref{fig:grpo} follows Qwen2.5-VL-7B-Instruct through training on a ReXTime video, with the same prompt at every stage.
The query asks what a man does after speaking in front of a car wash, so the queried moment lies between this speech and his next one.
The backbone mistakes the speech, the anchor, for the queried event.
After SFT, the notes already list the speech and the car washing after it, yet the answer still returns the speech.
After GRPO with the privileged objectives, the notes barely change, but the answer takes the washing from them, reaching an IoU of 74.07\%.
In this example, correct notes are not enough: answer-only SFT teaches the model to describe events, while privileged supervision helps the answer follow the query relation.

\begin{figure}[t]
\centering
\includegraphics[width=\linewidth]{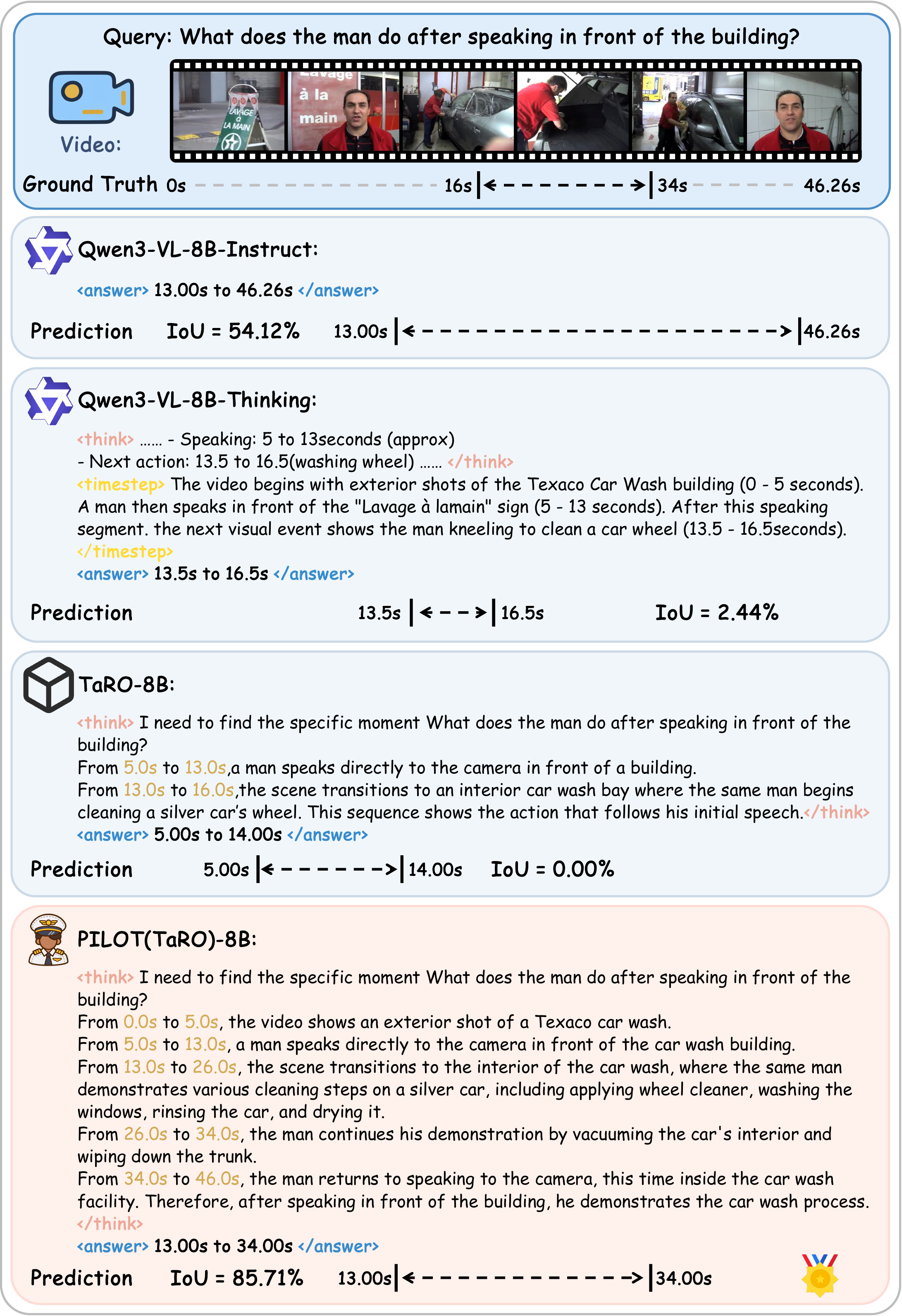}
\caption{Reasoning and localization on a real video from ReXTime. The queried moment (16--34s) is defined relative to an earlier speech. Reasoning models write timestamped notes before their predicted moment; notes are abridged.}
\label{fig:case}
\end{figure}

\textit{What does PILOT learn that the baselines miss?}
Figure~\ref{fig:case} compares models on the same video, where the reasoning baselines fail at different steps of the relation.
Qwen3-VL-8B-Thinking finds the speech, but its notes stop at the first action after it, a brief wheel wash, which it returns as the answer.
TaRO-8B goes one step further: its notes even state that the cleaning follows the speech, yet its answer covers the speech itself.
TaRO-8B with PILOT instead writes notes that resemble its training timelines, with contiguous events and explicit boundaries over the whole video, including the second speech that closes the queried span.
Its answer joins the events between the two speeches directly from these boundaries, reaching an IoU of 85.71\%.
Even its remaining error comes from the notes, which place a scene transition three seconds early, and the predicted start follows them.
In this case, PILOT not only writes complete, timestamped notes but also derives its answer from them.

\section{Conclusion}
\label{sec:conclusion}

This paper presented PILOT, a privileged-information learning paradigm for reasoning-based video moment retrieval.
To supervise the reasoning beyond answer-level rewards, PILOT draws on LUPI and uses a textual simulation of the world behind the video as the teacher, which supervises the evidence behind each answer through knowledge transfer and how each answer should change through similarity control.
Without additional training on real videos and at a lower training cost, PILOT generally improves both general-purpose and dedicated moment retrieval models on three benchmarks beyond answer-only training on the same textual videos, especially on relational queries.
Further analyses suggest that supervising the reasoning benefits the model even without notes at test time, while evidence intervention makes answers depend on the notes.

Future work could explore adaptive privileged supervision, where the simulation synthesizes worlds targeting the model's errors, making LUPI interactive.

\clearpage

{\small
\bibliographystyle{ieeenat_fullname}
\bibliography{references}
}

\clearpage
\appendix
\renewcommand{\thetable}{A\arabic{table}}
\renewcommand{\thefigure}{A\arabic{figure}}
\renewcommand{\theequation}{A\arabic{equation}}
\setcounter{table}{0}
\setcounter{figure}{0}
\setcounter{equation}{0}
\twocolumn[{%
  \centering
  {\LARGE\bfseries Appendix\par}
  \vspace{1.5em}
}]
\section{Implementation Details}
\label{sec:implementation}

\subsection{Data Construction}
\label{sec:app_data}

\begin{figure}[t]
\centering
\includegraphics[width=\linewidth]{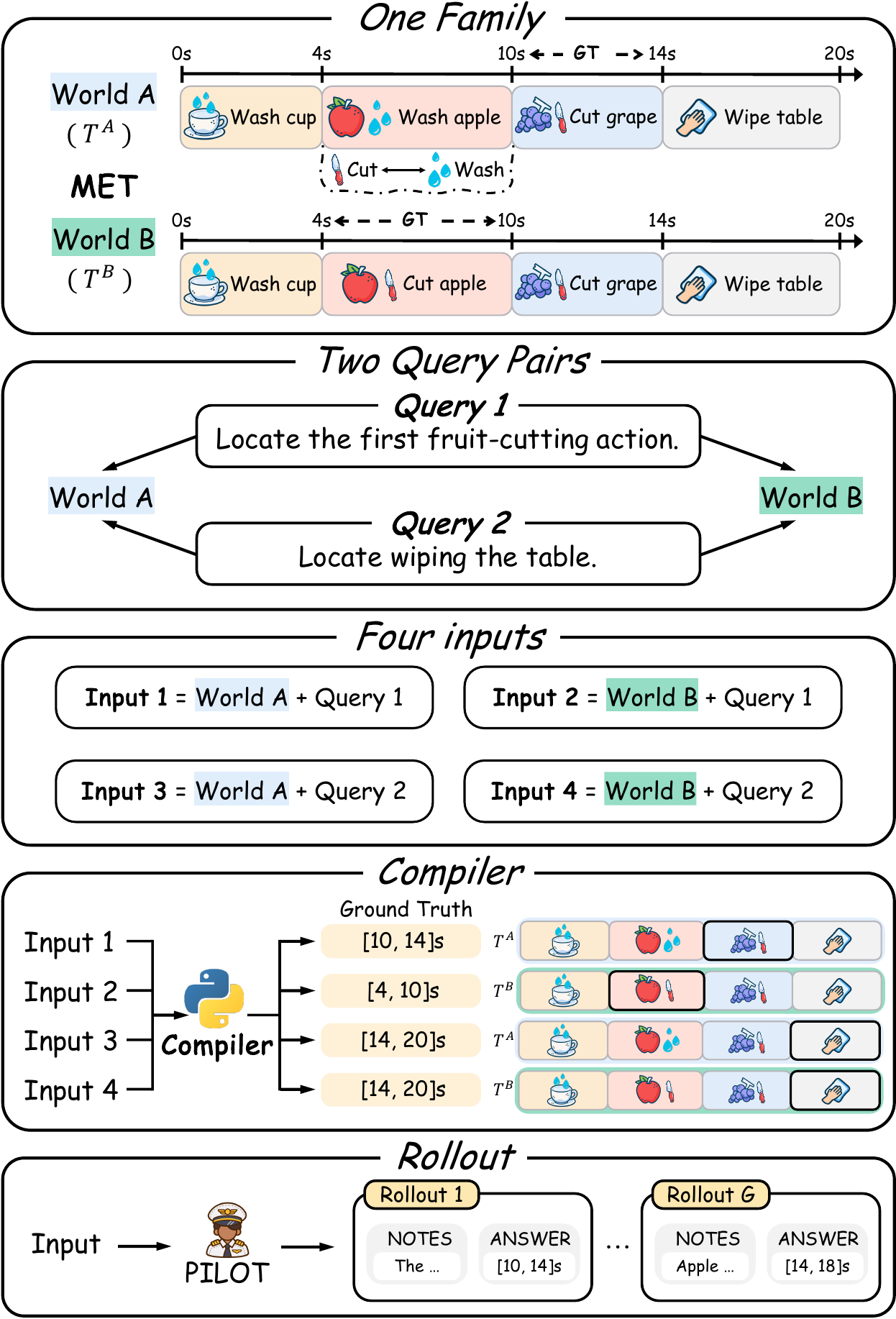}
\caption{Terms on a toy family. Two worlds differ by one edit and share two queries, giving two query pairs and four inputs; in each input, the world stands for its Tideo. The compiler computes the target of every input from its world, and the policy samples $G$ rollouts of notes and an answer per input.}
\label{fig:app_terms}
\end{figure}

\textbf{Terminology.}
Figure~\ref{fig:app_terms} illustrates the terms with a toy family.
One timeline is a \emph{world}, so $\mathcal T^A$ and $\mathcal T^B$ are worlds A and B.
In the figure, world B replaces washing the apple in world A with cutting it, and the Tideos of the two worlds form a MET pair.
A \emph{family}, short for the timeline family of Sec.~\ref{sec:timelines}, consists of the two worlds of one edit and their two queries.
Asking one query in both worlds gives a \emph{query pair}, so each family has two query pairs and four inputs, each one Tideo with one query.
Query~1 is the seed query itself and query~2 is written by the LLM author, and the edit moves the target of exactly one of them.
A relational query is defined through a reference event, which we call its \emph{anchor}.
A \emph{target} is the moment that the compiler computes for an input: the first fruit-cutting action moves from the grape at 10--14s in world A to the apple at 4--10s in world B, whereas wiping the table stays at 14--20s in both worlds.
A \emph{rollout} is one sampled output of notes and answer, and the policy samples $G$ rollouts per input.

\noindent
\textbf{Pipeline.}
Each family is built in four steps.
An LLM author writes two worlds from a seed query, and a compiler checks them and computes the targets.
An LLM reviewer then checks the worlds for contradictions, and a renderer turns each world into a Tideo.

\textbf{Step 1: World generation.}
We draw seed queries equally from the training split of each benchmark, none from an evaluation video.
For each family, the author receives a seed query, the type of edit, whether the target of query~1 should move, and target durations for the video and the queried moment.
The seed keeps the content plausible, and the durations keep each Tideo at a realistic length.

\textbf{Step 2: Target compilation.}
The compiler replays each timeline from start to end and rejects it if an action occurs while its required state does not hold.
The compiler then computes the target of each query from the timeline.
It also rejects queries that match no moment, and queries that match several moments without saying which one is meant.

\begin{table}[t]
\centering\footnotesize
\caption{Composition, construction, and statistics of the training set. Durations are in seconds, and the relative length of a target is its duration divided by the duration of its Tideo.}
\label{tab:app_data_stats}
\setlength{\tabcolsep}{3pt}
\begin{tabular}{lrrr}
\toprule
\multicolumn{4}{l}{\textit{Composition}} \\
Families / Tideos / inputs & \multicolumn{3}{r}{1{,}500 / 3{,}000 / 6{,}000} \\
Query pairs: changed / fixed target & \multicolumn{3}{r}{1{,}500 / 1{,}500} \\
\midrule
\multicolumn{4}{l}{\textit{Construction}} \\
Candidate families & \multicolumn{3}{r}{2{,}237} \\
Accepted & \multicolumn{3}{r}{67\%} \\
Rejected by compiler / reviewer & \multicolumn{3}{r}{30\% / 3\%} \\
LLM cost, total / per family & \multicolumn{3}{r}{\$17 / \$0.01} \\
\midrule
\multicolumn{4}{l}{\textit{Distributions}} \\
 & Mean & Median & Range \\
Tideo duration & 92.6 & 77.5 & 4.5--307.0 \\
Target duration & 39.5 & 23.6 & 1.0--294.3 \\
Events per Tideo & 6.7 & 6 & 2--25 \\
Observations per Tideo & 7.1 & 7 & 2--25 \\
\midrule
\multicolumn{4}{l}{\textit{Target position}} \\
Relative length (mean / median) & \multicolumn{3}{r}{0.45 / 0.35} \\
\bottomrule
\end{tabular}
\end{table}

\textbf{Step 3: Consistency review.}
The reviewer checks both worlds of a family for physical or common-sense contradictions, without seeing the queries or the targets.

\textbf{Step 4: Tideo rendering.}
The renderer places the sentences of each event at timestamped points in the Tideo, so the layout is sparse and regular, like sampled frames.

\noindent
\textbf{Statistics.}
Table~\ref{tab:app_data_stats} summarizes the training set and its construction.
The compiler rejects about ten times as many candidates as the reviewer, so most faulty worlds are caught by the rule-based check.
The 1{,}750-family point in Figure~\ref{fig:scale} uses 250 more families from the same pipeline.
Appendix~\ref{sec:app_family_example} shows one family, from its edit to both Tideos and the privileged targets of both of its queries.

\subsection{Training}
\label{sec:app_training}

\textbf{Setup.}
SFT is trained for one epoch on all 6{,}000 inputs with the loss applied only to the final answer, and GRPO then adds the privileged objectives.
Both stages train only the LoRA weights and keep the visual encoder, embeddings, output head, and base weights frozen.
All backbones share the settings in Table~\ref{tab:app_hparams}, including all loss weights.

\begin{table}[t]
\centering\footnotesize
\caption{Training hyperparameters.}
\label{tab:app_hparams}
\setlength{\tabcolsep}{4pt}
\begin{tabular}{ll}
\toprule
Parameter & Value \\
\midrule
SFT / GRPO steps & 375 / 375 \\
SFT / GRPO batch & 16 inputs / 8 pairs (16 inputs) \\
Group size $G$ / rollout temperature & 8 / 1.0 \\
Max new tokens (rollout / reader) & 384 / 32 \\
Peak learning rate (SFT / GRPO) & $10^{-5}$ / $5\times10^{-6}$ \\
Warm-up steps / schedule & 10 / cosine to $0.1\times$ \\
AdamW $(\beta_1,\beta_2)$ / weight decay & $(0.9, 0.95)$ / 0 \\
Gradient clipping & 1.0 \\
LoRA rank / scale / dropout & 8 / 16 / 0 \\
LoRA modules & \texttt{q,k,v,o\_proj} (language) \\
KL coefficient / PPO clip & 0.02 / 0.2 \\
Distance weight $\eta$ & 0.2 \\
$\alpha_{\mathrm{pair}}$ / $\alpha_{\mathrm{int}}$ & 0.3 / 0.3 \\
$\lambda_z$ / $\lambda_y$ & 0.05 / 0.05 \\
\bottomrule
\end{tabular}
\end{table}

\noindent
\textbf{Evidence intervention.}
The reader in Eq.~\eqref{eq:intervention} is the frozen reference policy $\pi_{\mathrm{ref}}$, that is, the SFT model, and it sees only the query and the notes.
The reward is zero if a note line cannot be parsed, if no line overlaps the prediction, or if the reader's output cannot be parsed; a reader answer of insufficient has zero IoU with the prediction.
Since the reward measures whether the answer depends on the cited lines, we pair it with timeline supervision of the notes.

\noindent
\textbf{Coarse notes.}
The \textit{Coarse notes} in Table~\ref{tab:reliance} differ from \textit{Exact notes} only in their timestamps, which are rounded to the nearest 2 seconds; the text, line order, input, and final answer are unchanged, isolating boundary precision.

\noindent
\textbf{Training without $\mathcal T^B$.}
Table~\ref{tab:stage_data}(b) compares training with and without $\mathcal T^B$ under localization rewards only.
To match the 6{,}000-input budget, the control repeats the 3{,}000 inputs of world A and has its own SFT stage on world A.

\noindent
\textbf{Hardware.}
Each model is trained on two H200 GPUs, with the same total batch size in both stages.

\subsection{Evaluation Protocol}
\label{sec:app_inference}

\textbf{ReXTime protocol.}
On ReXTime, the model receives only the question, without answer options, and must localize the event that answers it.
Every query counts in the denominator, and an invalid or missing answer scores zero.

\noindent
\textbf{Backbones.}
The Qwen backbones are instruction-tuned without being trained to reason before answering, and prompting them to do so often yields refusals, truncated outputs, or unparsable answers.
To compare them under one valid prompt, the Qwen backbones and their Tideo SFT and PILOT versions in Table~\ref{tab:main} use an inference prompt that asks only for the interval, so they answer directly.
Their gains over Tideo SFT therefore reflect how supervising the reasoning in training changes the policy, in line with Table~\ref{tab:reliance}, where exact-note supervision helps even without test-time notes.
Since our training teaches the model to write notes before answering, the fine-tuned models can also follow a prompt that asks for reasoning.
Figure~\ref{fig:grpo} uses such a prompt at every stage to show the notes, including for the backbone, whose output on the video in that figure can still be parsed.

\noindent
\textbf{Video sampling.}
All backbones read videos at a target of 2 FPS, with at most 1{,}024 frames and 4{,}096 visual tokens.

\noindent
\textbf{Decoding.}
The prompts are given in Appendix~\ref{sec:app_prompts_inference}.
Decoding is greedy with a repetition penalty of 1.05.

\subsection{Baselines and Cost Measurement}
\label{sec:app_baselines}

\textbf{Baselines.}
On ReXTime, we evaluate the released checkpoints of methods not used as backbones under the same protocol, with the same split, queries, and metrics, while each method keeps its own video preprocessing and output rule.
The gains of PILOT are always computed against our own evaluation of the same backbone.

\noindent
\textbf{Training cost.}
Table~\ref{tab:cost} estimates training cost from timing runs.
In each run, we train until the step time stabilizes, after warm-up and caching effects, and then measure the average time per step.
All runs start from the same Qwen2.5-VL-3B SFT checkpoint on the same GPU, with the same rollout settings and each method's own rewards.
Each run includes the extra work of its method: the forward pass on shuffled frames for TaRO, and for PILOT both worlds, all rewards, the reader calls, and the auxiliary loss.
For VideoChat-R1.5, we approximate its mixed-task training by its moment retrieval branch alone.
Each step of a timing run processes two inputs, one A/B pair for PILOT.

In Table~\ref{tab:cost}, \textit{Video-free post-training} refers only to the stage being compared, since backbones such as Time-R1 and TaRO were trained on real videos before.
\textit{No video annotation} means that no annotation beyond moment labels, such as dense captions, is used. PILOT uses neither and compiles every target from the written timelines.

\section{Additional Results}
\label{sec:app_results}

\subsection{Results on Charades-STA}
\label{sec:app_charades}

Charades-STA~\cite{gao2017tall} contains short indoor videos, and each query describes a single action.
None of its queries is used as a seed, so it offers a further test of how well PILOT generalizes.
Table~\ref{tab:app_charades} reports the general-purpose and TaRO backbones on its 3{,}720 test queries, with the prompts used for ActivityNet Captions and QVHighlights.

General-purpose MLLMs improve in every metric, and the privileged objectives further raise mIoU over Tideo SFT for every size.
Since these models answer without notes at test time, the gain shows that what PILOT teaches on Tideos carries over to unseen real videos.

TaRO models start far above the general-purpose MLLMs of the same size, and PILOT changes their mIoU by $-0.2$, $-0.9$, and $-2.9$ points for 3B, 7B, and 8B.
Charades-STA leaves little room for PILOT on these models.
Its queries each name a single action in a short clip, so localizing the action is most of the task and relations between events, which PILOT supervises, rarely matter.
TaRO also reports that its reasoning barely affects accuracy on Charades-STA~\cite{zheng2026temporal}, so objectives that act through the reasoning have little to improve.
For 7B and 8B, the drop already appears in Tideo SFT, and on all three sizes the privileged objectives change mIoU by at most 0.6 points.

\begin{table}[t]
\centering\footnotesize
\caption{Results on Charades-STA (test, 3{,}720 queries) for the general-purpose and TaRO backbones. Rows follow Table~\ref{tab:main}, and subscripts give the change over the backbone.}
\label{tab:app_charades}
\setlength{\tabcolsep}{2.2pt}
\begin{tabular}{lccccc}
\toprule
Models & Size & R1@0.3 & R1@0.5 & R1@0.7 & mIoU \\
\midrule
Qwen2.5-VL-Instruct~\cite{bai2025qwen25vl} & 3B & 52.7 & 32.4 & 16.1 & 35.0 \\
\rowcolor{sftrow}\quad +Tideo SFT & 3B & 58.3\gain{5.6} & 35.1\gain{2.7} & 17.3\gain{1.2} & 38.1\gain{3.1} \\
\rowcolor{pilotrow}\quad +PILOT & 3B & 59.6\gain{6.9} & 35.9\gain{3.5} & 16.7\gain{0.6} & 38.9\gain{3.9} \\
Qwen2.5-VL-Instruct~\cite{bai2025qwen25vl} & 7B & 67.2 & 48.6 & 25.9 & 44.8 \\
\rowcolor{sftrow}\quad +Tideo SFT & 7B & 69.8\gain{2.6} & 50.1\gain{1.5} & 26.5\gain{0.6} & 46.7\gain{1.9} \\
\rowcolor{pilotrow}\quad +PILOT & 7B & 72.5\gain{5.3} & 52.8\gain{4.2} & 29.6\gain{3.7} & 48.9\gain{4.1} \\
Qwen3-VL-Instruct~\cite{bai2025qwen3vl} & 8B & 74.5 & 50.8 & 23.8 & 47.7 \\
\rowcolor{sftrow}\quad +Tideo SFT & 8B & 78.0\gain{3.5} & 58.5\gain{7.7} & 30.8\gain{7.0} & 52.1\gain{4.4} \\
\rowcolor{pilotrow}\quad +PILOT & 8B & 80.4\gain{5.9} & 63.1\gain{12.3} & 35.5\gain{11.7} & 54.8\gain{7.1} \\
\midrule
TaRO~\cite{zheng2026temporal} & 3B & 72.8 & 55.1 & 29.0 & 49.5 \\
\rowcolor{sftrow}\quad +Tideo SFT & 3B & 73.2\gain{0.4} & 55.5\gain{0.4} & 29.9\gain{0.9} & 49.9\gain{0.4} \\
\rowcolor{pilotrow}\quad +PILOT & 3B & 72.7\loss{0.1} & 55.1\gain{0.0} & 28.3\loss{0.7} & 49.3\loss{0.2} \\
TaRO~\cite{zheng2026temporal} & 7B & 80.1 & 65.5 & 39.9 & 56.0 \\
\rowcolor{sftrow}\quad +Tideo SFT & 7B & 79.7\loss{0.4} & 64.1\loss{1.4} & 38.3\loss{1.6} & 55.4\loss{0.6} \\
\rowcolor{pilotrow}\quad +PILOT & 7B & 79.6\loss{0.5} & 63.3\loss{2.2} & 37.9\loss{2.0} & 55.1\loss{0.9} \\
TaRO~\cite{zheng2026temporal} & 8B & 83.4 & 68.8 & 43.1 & 58.4 \\
\rowcolor{sftrow}\quad +Tideo SFT & 8B & 81.3\loss{2.1} & 65.1\loss{3.7} & 37.0\loss{6.1} & 55.8\loss{2.6} \\
\rowcolor{pilotrow}\quad +PILOT & 8B & 81.1\loss{2.3} & 64.1\loss{4.7} & 37.0\loss{6.1} & 55.5\loss{2.9} \\
\bottomrule
\end{tabular}
\end{table}

\subsection{Per-Backbone Analysis}
\label{sec:app_backbones}

Time-R1 is the exception on QVHighlights in Table~\ref{tab:main}: PILOT falls below the backbone for 7B and below Tideo SFT for 3B, whereas every other backbone improves over both.
Both cases are explained by the \emph{reuse rate}, the share of answers whose endpoints both appear in the model's own notes, which Table~\ref{tab:app_timer1} reports at each stage of training.

For 7B, the drop comes from SFT separating the answer from the notes.
By the end of SFT, both the reuse rate and mIoU have fallen.
Because SFT supervises only the answer, the answer drifts away from the notes and their evidence.
GRPO rewards answers that rely on the notes, so it raises the reuse rate again and recovers most of the lost mIoU, bringing PILOT close to the backbone.

For 3B, the notes carry little evidence beyond the answer.
The backbone's answers almost always reuse an interval from its notes, and SFT lowers this reuse while improving mIoU, so answers that depart from the notes are more accurate.
GRPO ties the answer to the notes again, raising the rate but lowering mIoU.

Both sizes show that tying the answer to the notes helps only when they carry more evidence than the answer.

\begin{table}[t]
\centering\footnotesize
\caption{Time-R1 on QVHighlights. SFT$k$: $k$ SFT steps; SFT375 is Tideo SFT, +GRPO is PILOT. Inv.: invalid outputs. Reuse: answers whose endpoints both appear in the model's notes.}
\label{tab:app_timer1}
\setlength{\tabcolsep}{2.6pt}
\begin{tabular}{llrrrrrr}
\toprule
 & Stage & R1@.3 & R1@.5 & R1@.7 & mIoU & Inv. & Reuse \\
\midrule
3B & Backbone & 51.6 & 28.1 & 10.3 & 33.6 & 2 & 93.8 \\
 & SFT375 & 55.0 & 29.4 & 12.8 & 36.0 & 0 & 56.2 \\
\rowcolor{pilotrow} & +GRPO & 53.0 & 28.4 & 12.5 & 34.7 & 0 & 74.3 \\
\midrule
7B & Backbone & 78.6 & 63.3 & 43.2 & 57.5 & 9 & 70.8 \\
 & SFT90 & 78.2 & 63.6 & 42.6 & 56.8 & 11 & 71.3 \\
 & SFT180 & 78.1 & 61.4 & 41.0 & 55.8 & 9 & 69.5 \\
 & SFT375 & 78.1 & 60.0 & 38.2 & 55.2 & 6 & 53.7 \\
\rowcolor{pilotrow} & +GRPO & 79.9 & 62.1 & 40.4 & 57.0 & 1 & 63.0 \\
\bottomrule
\end{tabular}
\end{table}

\subsection{Component Ablation on QVHighlights}
\label{sec:app_ablation_qvh}

We repeat the ablation of Table~\ref{tab:ablation} on QVHighlights, whose queries describe one event rather than its relation to another, and Table~\ref{tab:app_ablation_qvh} gives the results.
On these queries, almost all of the gain comes from timeline supervision.
It gives 4.7 of the 4.9-point mIoU gain over the localization reward alone, and every configuration with it outperforms every configuration without it in every metric.
Evidence intervention and paired relations barely change mIoU, whether used alone or added to timeline supervision.
On ReXTime, by contrast, these two objectives give 1.7 of the 3.0-point gain in Table~\ref{tab:ablation}.
On QVHighlights, GRPO with localization rewards alone trails Tideo SFT, so the gain there comes from the privileged objectives, mainly timeline supervision.

The two objectives add little on QVHighlights because, when a query names its event directly, both reduce to localization.
Evidence intervention removes the note lines that overlap the prediction; for such a query, these lines are all of the evidence, so the reward mostly follows accuracy, like the localization reward.
An edit moves the target together with the named event, so predicting the change amounts to localizing the event in both worlds.
On a relational query, the anchor lines survive the removal, and an edit can change which event answers the query, so both rewards carry information beyond localization.
The same reasoning explains why adding evidence intervention to timeline supervision slightly lowers every metric in Table~\ref{tab:app_ablation_qvh}, most at R1@0.7.
Since the reader can barely localize the event once the overlapping lines are removed, the reward reduces to $u$ times the IoU between the answer and the reader's prediction from the full notes.
The reader is the frozen SFT model, whose predicted boundaries are likely coarser than those in the target notes, so this reward can pull the answer toward coarser boundaries; R1@0.7 also drops on ReXTime in Table~\ref{tab:ablation}.
Adding paired relations offsets this drop, and the full model reaches the highest R1@0.3, R1@0.5, and mIoU.

\begin{table}[t]
\centering
\caption{Component ablation on QVHighlights, with TaRO-3B as the backbone. Columns follow Table~\ref{tab:ablation}.}
\label{tab:app_ablation_qvh}
\small
\setlength{\tabcolsep}{4.5pt}
\begin{tabular}{ccc cccc}
\toprule
T & I & P & R1@0.3 & R1@0.5 & R1@0.7 & mIoU \\
\midrule
 &  &  & 67.0 & 45.5 & 23.2 & 45.2 \\
\checkmark &  &  & 74.7 & 53.0 & \textbf{28.8} & 49.9 \\
 & \checkmark &  & 67.4 & 45.8 & 23.9 & 45.3 \\
 &  & \checkmark & 67.6 & 45.9 & 23.6 & 45.4 \\
\checkmark & \checkmark &  & 74.4 & 52.9 & 28.2 & 49.6 \\
\checkmark &  & \checkmark & 75.2 & 53.4 & 28.3 & 49.9 \\
 & \checkmark & \checkmark & 67.2 & 45.7 & 23.2 & 45.2 \\
\rowcolor{pilotrow}\checkmark & \checkmark & \checkmark & \textbf{75.5} & \textbf{54.0} & 28.5 & \textbf{50.1} \\
\bottomrule
\end{tabular}
\end{table}

\subsection{Notes Swap}
\label{sec:app_swap}

Training on Tideos could improve the notes that a model writes about a real video, the way it answers from notes, or both.
To separate the two, we swap notes on ReXTime between TaRO-3B, denoted $B$, and TaRO-3B with PILOT, denoted $P$.
Each model writes notes with the TaRO prompt, and an answering model, the same or the other, then generates only the answer from these notes.
The video and prompt are the same in all four cases.
We keep the 913 queries for which both models finish their notes.

\begin{table}[t]
\centering\footnotesize
\caption{Notes swap on 913 ReXTime queries between TaRO-3B ($B$) and TaRO-3B with PILOT ($P$).}
\label{tab:swap}
\setlength{\tabcolsep}{4pt}
\begin{tabular}{llcccc}
\toprule
Notes & Answer & R1@0.3 & R1@0.5 & R1@0.7 & mIoU \\
\midrule
$B$ & $B$ & 30.56 & 18.40 & 7.23 & 21.99 \\
$B$ & $P$ & 32.86 & 19.61 & 8.00 & 23.44 \\
$P$ & $B$ & 32.86 & 19.39 & 8.65 & 23.66 \\
\rowcolor{pilotrow}$P$ & $P$ & \textbf{35.16} & \textbf{21.03} & \textbf{9.97} & \textbf{25.09} \\
\bottomrule
\end{tabular}
\end{table}

In Table~\ref{tab:swap}, replacing the notes of TaRO-3B with those of PILOT raises mIoU by about 1.7 points whichever model answers, and using PILOT as the answering model raises it by about 1.4 points whichever notes it reads.
The two gains add up, so using PILOT for both notes and answers gives the highest score in every metric.
Training on Tideos thus appears to improve both the notes written on real videos and the answers derived from them, by similar amounts.
The comparison of the two answering models on the same notes is the more direct test of reasoning: since both read identical notes, the gain of $P$ reflects how it derives the moment from them, the step that the target notes supervise.

Because the answering model must take given notes, often written by the other model, notes and answers can no longer be generated in one continuous pass and need separate prompts and answer parsing.
These scores are therefore not directly comparable with those in Tables~\ref{tab:main} and~\ref{tab:reliance}.

\subsection{Note Analysis}
\label{sec:app_notes}

Figure~\ref{fig:reader} shows that an external reader localizes better from the notes of models trained with fuller timeline supervision, which we take as evidence that these notes are more accurate.
The same result could, however, arise from a change in note form rather than content.
Longer notes would give the reader more timestamps to choose from, and notes that copy more of the query would let the reader match words rather than events.
To rule out these explanations, Table~\ref{tab:app_notes} reports, for the models of Figure~\ref{fig:reader}, the length of their notes, how often the notes repeat the query, and how often the reader abstains.
As in Figure~\ref{fig:reader}, all variants are trained without evidence intervention, whose reward itself uses a reader.
Abstentions and invalid reader outputs score zero.

\begin{table}[t]
\centering\footnotesize
\caption{External-reader localization and note form on ReXTime with TaRO-3B. Abst.: reader abstentions. Query: notes containing the query text. Lines: timestamped lines per note.}
\label{tab:app_notes}
\setlength{\tabcolsep}{2.4pt}
\begin{tabular}{l rrr rr}
\toprule
 & \multicolumn{3}{c}{External reader} & \multicolumn{2}{c}{Note form} \\
\cmidrule(lr){2-4}\cmidrule(lr){5-6}
Notes & R1@.5 & mIoU & Abst. & Query & Lines \\
\midrule
TaRO-3B & 13.6 & 17.1 & 125 & 94.3 & 2.32 \\
Answer only & 16.1 & 19.4 & 132 & 89.3 & 2.23 \\
Coarse notes & 17.5 & 20.4 & 117 & 89.7 & 2.24 \\
Exact notes & 18.2 & 20.6 & 101 & 90.3 & 2.28 \\
\bottomrule
\end{tabular}
\end{table}

From answer-only to exact-note supervision, reader mIoU rises, while the notes keep the same length and repeat the query about equally often.
Repeating the query is also not associated with better reading, since TaRO-3B repeats it most often yet gives the lowest reader scores.
In addition, the reader abstains less often on exact notes, indicating that it more often finds the queried event in them.
These results suggest that the gain comes from more accurate events and timestamps in the notes, not from a change in their form.
The coarse notes further separate events from timestamps.
Coarse-note supervision already gives most of the reader gain of exact notes over answer-only supervision, so most of it comes from which events the notes record.
Exact timestamps add the rest and reduce abstentions further, so the reader finds the queried event more often when the notes also carry exact boundaries.
Timeline supervision thus changes which events the notes record and how precisely they are timed, while their form stays the same.

\onecolumn
\raggedbottom
\subsection{Qualitative Examples}
\label{sec:app_qualitative}

Figures~\ref{fig:app_case_event}--\ref{fig:app_case_direction} compare models on four ReXTime queries with TaRO-8B as the backbone.
The notes are raw outputs and may mention things that the video does not show, so we focus on their organization and how the answer uses them.

\textbf{Case 1: Event selection.}
In Figure~\ref{fig:app_case_event}, the query asks what the woman does after experiencing discomfort.
She touches her face early in the video and rests her head on the counter much later, and the ground truth covers the later part.
TaRO-8B and its Tideo SFT version start from the first sign of discomfort and stop long before the head rest.
Qwen3-VL-8B-Thinking finds the head rest but mistakes it for the discomfort and returns only the head lift that follows.
TaRO-8B with PILOT instead writes contiguous events over the whole video, including the head rest, and answers with the head rest and what follows it.

\begin{center}
\includegraphics[width=0.86\textwidth,height=0.72\textheight,keepaspectratio]{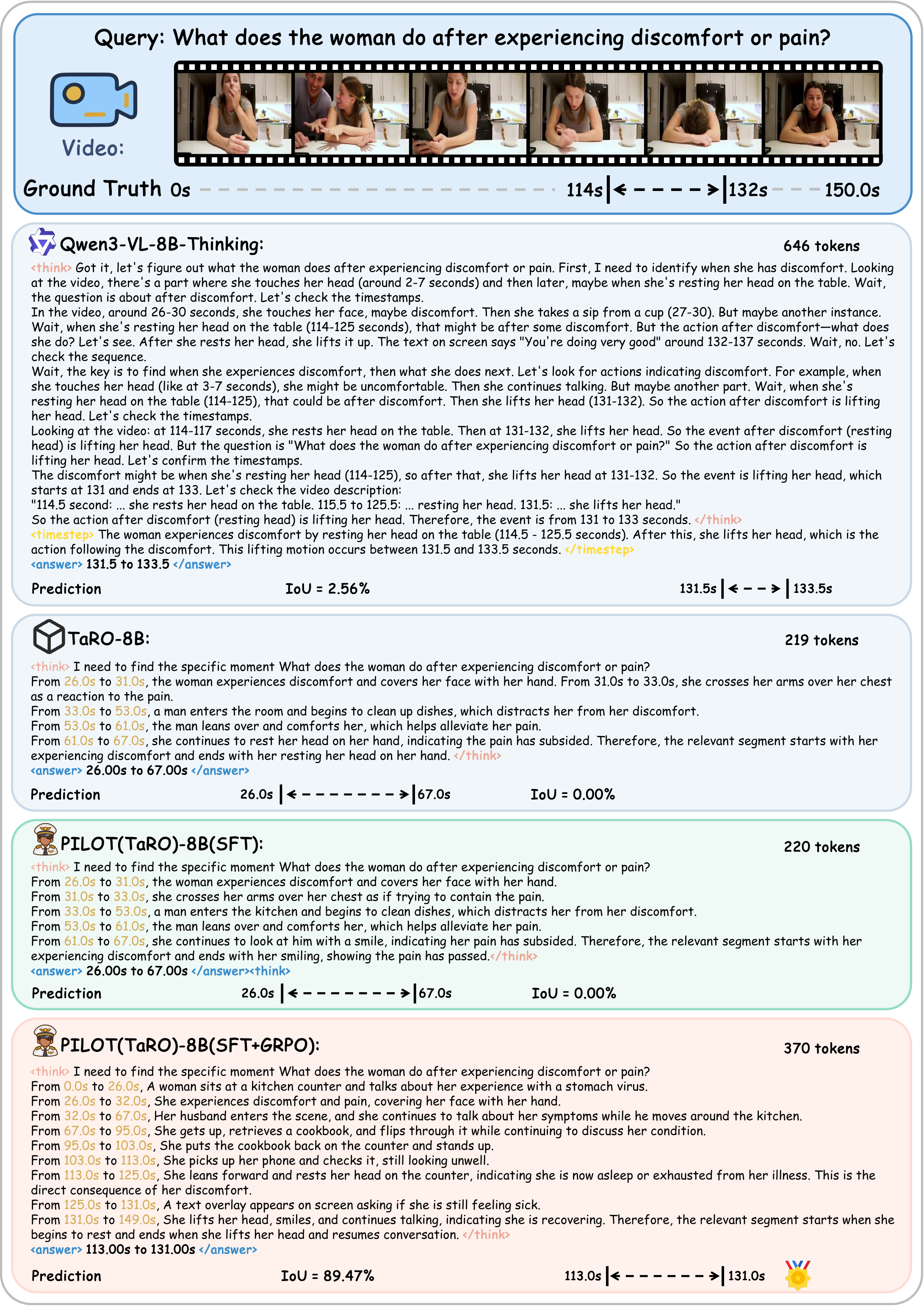}
\captionof{figure}{Case 1, event selection. ReXTime query \texttt{qvh\_val282}. The notes are raw model outputs.}\label{fig:app_case_event}
\end{center}

\clearpage

\textbf{Case 2: Temporal coverage.}
In Figure~\ref{fig:app_case_cover}, the query asks why the cake is shaped like a shoe, and the ground truth covers most of the making and decorating.
Qwen3-VL-8B-Thinking returns only the molding step.
TaRO-8B and its Tideo SFT version stop early, and so do their notes.
The notes of TaRO-8B with PILOT continue through the fine decoration, and so does its answer, which covers almost the whole ground truth, from the molding to the final decoration.

\begin{center}
\includegraphics[width=0.86\textwidth,height=0.82\textheight,keepaspectratio]{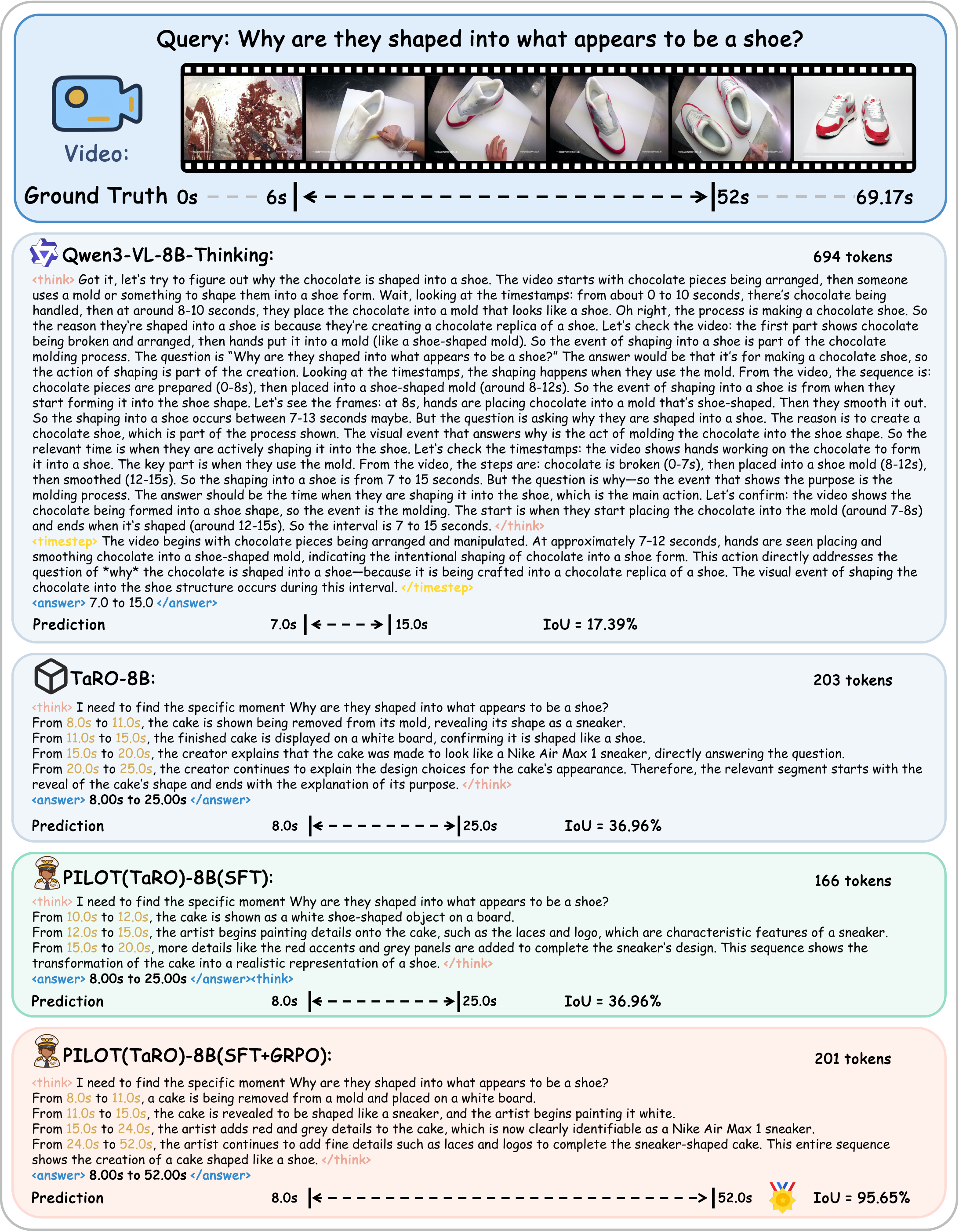}
\captionof{figure}{Case 2, temporal coverage. ReXTime query \texttt{anet\_val1161}. The notes are raw model outputs.}\label{fig:app_case_cover}
\end{center}

\clearpage

\textbf{Case 3: Action outcome.}
In Figure~\ref{fig:app_case_result}, the query asks what happens when the child is released down the hill, and the ground truth covers the release and the whole ride.
TaRO-8B stops soon after the ride begins.
Here the gain already appears in Tideo SFT, whose notes and answer follow the whole ride, and TaRO-8B with PILOT retains this answer.
Qwen3-VL-8B-Thinking repeats one description until it reaches the 4{,}096-token limit and gives no final answer.

\begin{center}
\includegraphics[width=0.86\textwidth,height=0.82\textheight,keepaspectratio]{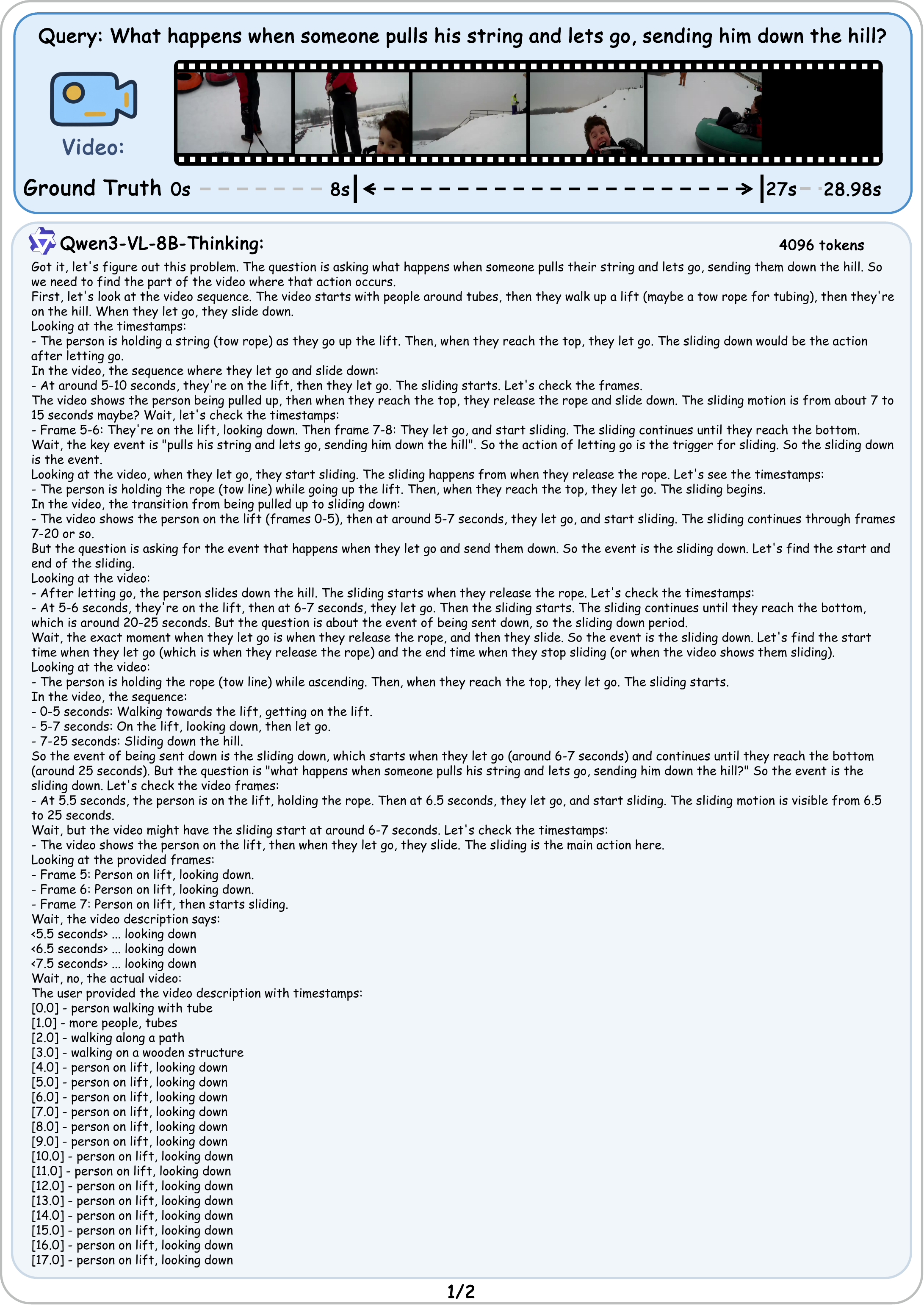}
\captionof{figure}{Case 3, action outcome. ReXTime query \texttt{anet\_val1918}. Part of the repetitive Qwen3-VL-8B-Thinking output is omitted.}\label{fig:app_case_result}
\end{center}

\clearpage
\begin{center}
\includegraphics[width=0.86\textwidth,height=0.9\textheight,keepaspectratio]{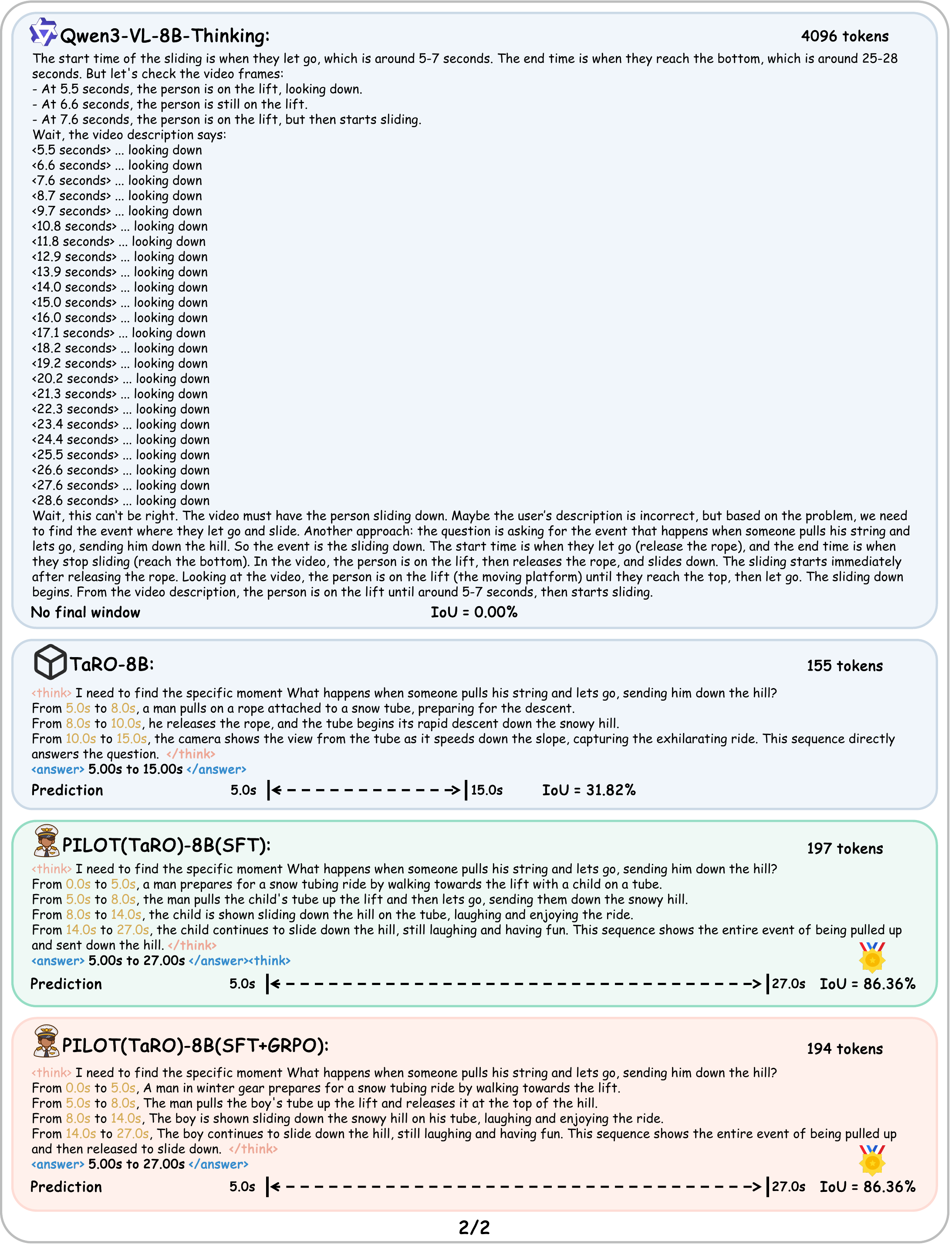}
\addtocounter{figure}{-1}
\captionof{figure}{Case 3, continued.}
\end{center}

\clearpage

\textbf{Case 4: Relation direction.}
In Figure~\ref{fig:app_case_direction}, the query asks what happens before the girl speaks to the camera, so the speech is only the anchor.
TaRO-8B, its Tideo SFT version, and VideoChat-R1.5 nevertheless return the speech or the time around it.
Time-R1-3B also includes the speech, and Time-R1-7B returns most of the video, covering both the answer and the speech.
Qwen3-VL-8B-Thinking reasons that the shuffleboard game comes first but keeps only its end.
TaRO-8B with PILOT returns the game that precedes the speech, following the direction of the relation.

\begin{center}
\includegraphics[width=0.86\textwidth,height=0.82\textheight,keepaspectratio]{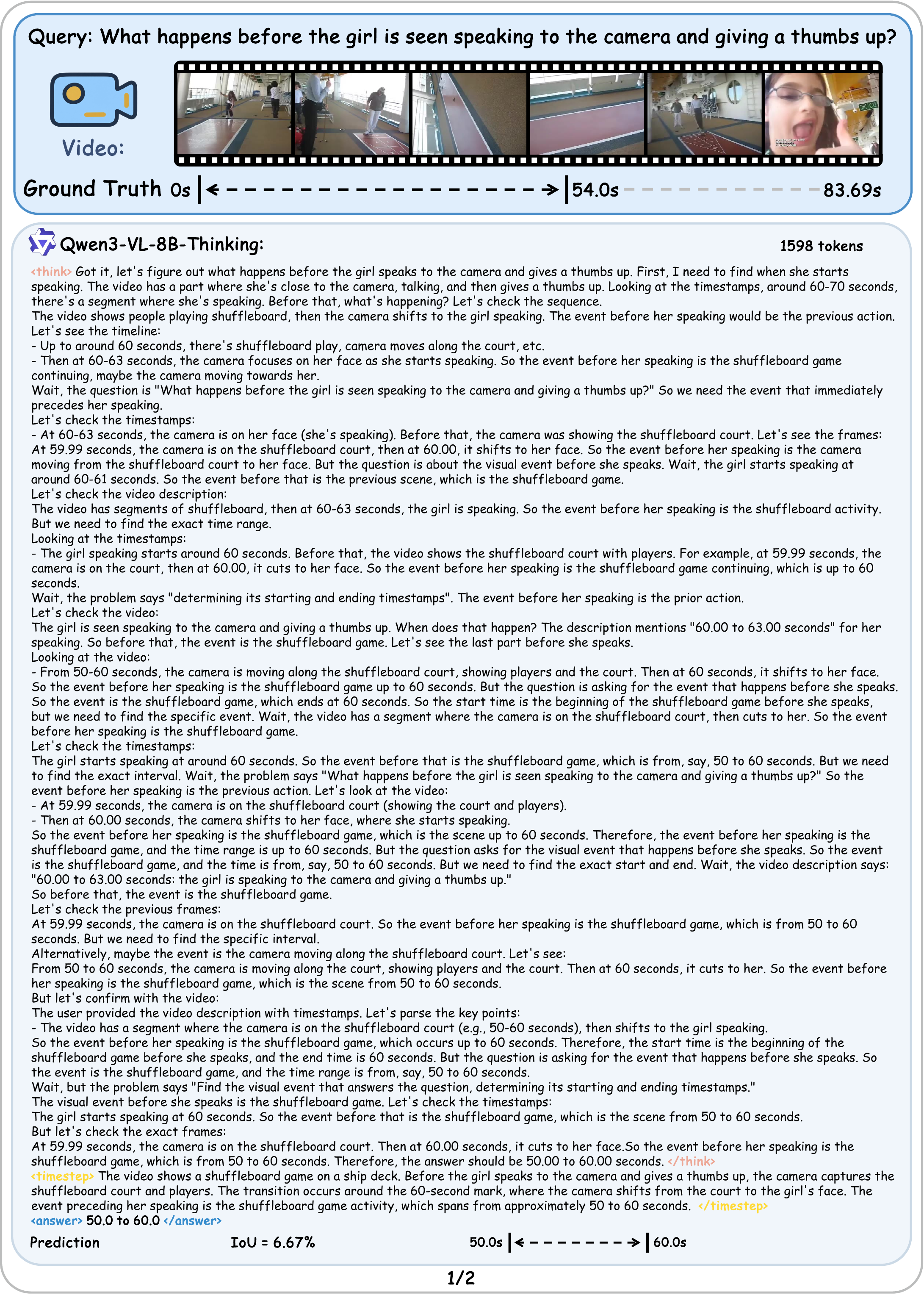}
\captionof{figure}{Case 4, relation direction. ReXTime query \texttt{anet\_val375}. The notes are raw model outputs.}\label{fig:app_case_direction}
\end{center}

\clearpage
\begin{center}
\includegraphics[width=0.86\textwidth,height=0.9\textheight,keepaspectratio]{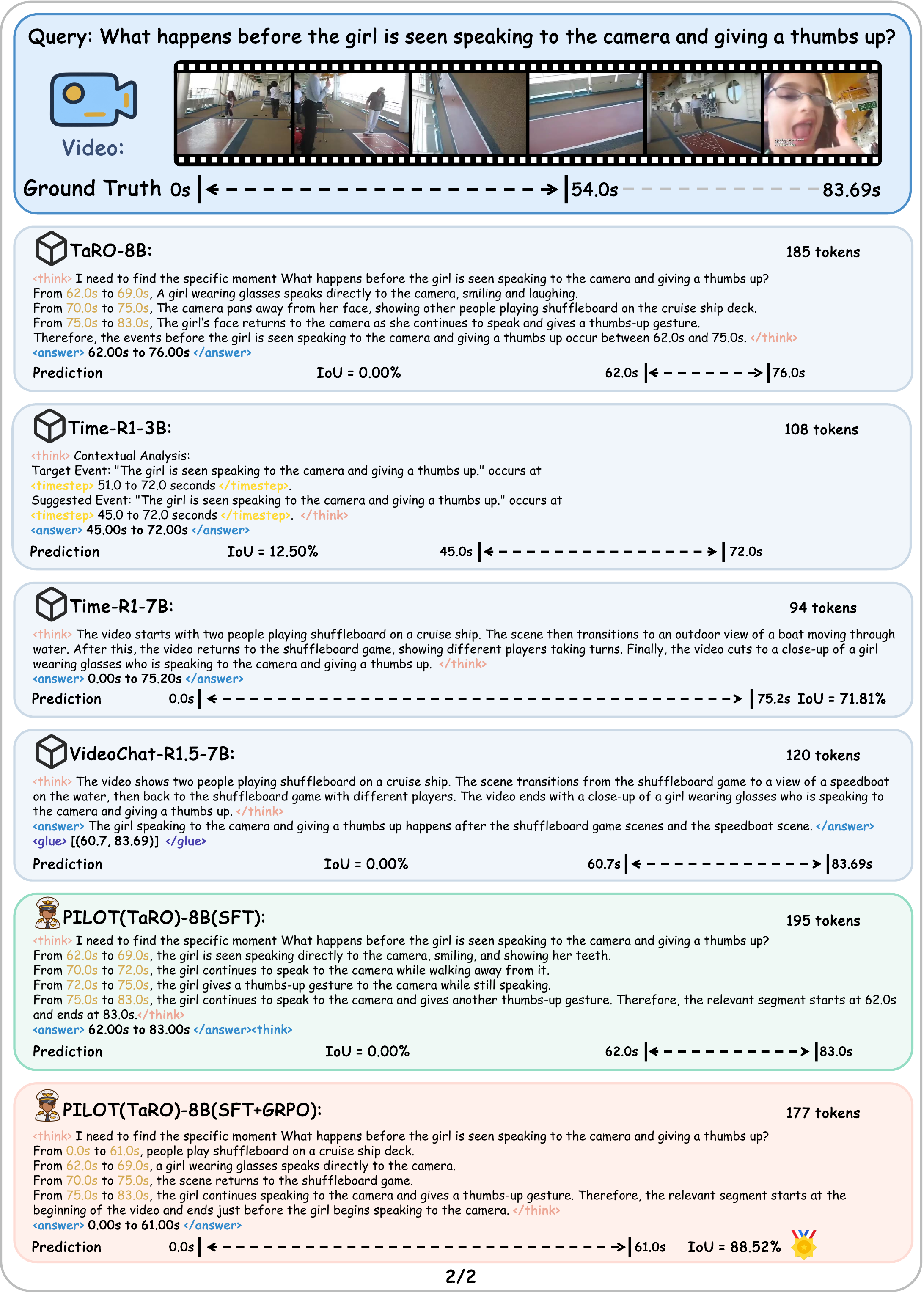}
\addtocounter{figure}{-1}
\captionof{figure}{Case 4, continued.}
\end{center}

\clearpage

\textbf{Failure case.}
PILOT can also fail, as in Figure~\ref{fig:app_case_failure}.
The query asks how the baby is made happy and laughing as he swings back and forth, and the ground truth covers the swinging.
TaRO-3B describes only the swinging and answers with it.
TaRO-3B with PILOT writes a note from 28 to 54 seconds in which a man and two women take turns swinging the baby, and this note alone would reach an IoU of 96.15\%.
The answer of TaRO-3B with PILOT, however, covers the two earlier notes and misses the swinging.
The two earlier notes are partly wrong, describing a woman held like a baby on a swing and a baby who hits 30 keystrokes, but one of them says that the dad captures his happy smiles in an attempt to make him laugh, which is worded close to the query.
The correct note, in contrast, adds that the baby falls at one point, which seems to contradict a very happy baby.
The answer thus appears to follow the note worded like the query rather than the note that describes the swinging.
The case shows two limits of training on Tideos: it does not correct what the model perceives, so wrong events can still enter the notes, and privileged supervision cannot ensure that the answer follows the right note when a wrong one is worded closer to the query, as the note about the dad is here.

\begin{center}
\includegraphics[width=0.86\textwidth,height=0.76\textheight,keepaspectratio]{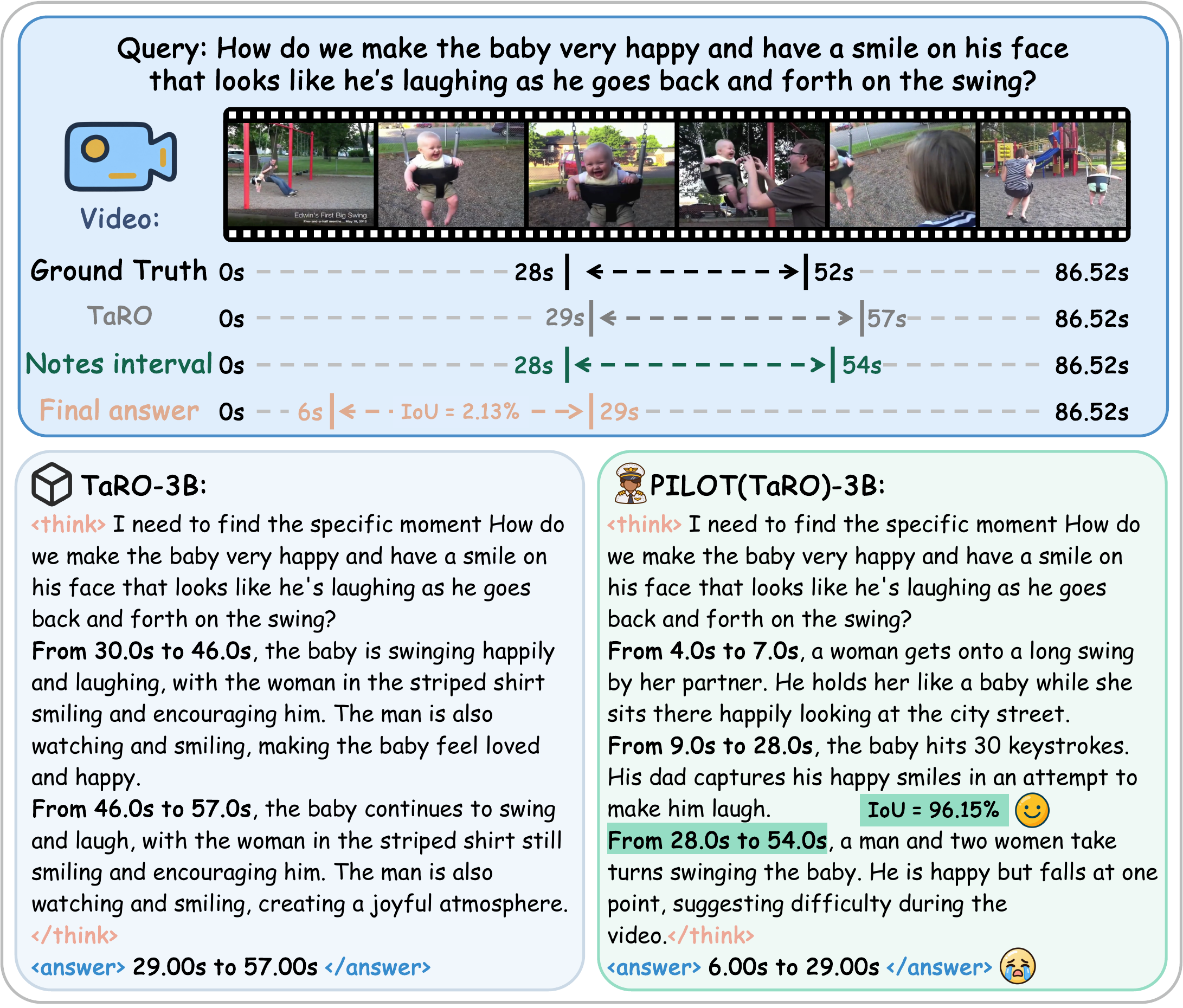}
\captionof{figure}{Failure case. ReXTime query \texttt{anet\_val2871}. The notes are raw model outputs.}\label{fig:app_case_failure}
\end{center}

\twocolumn
\flushbottom

\section{Discussion}
\label{sec:app_discussion}

\subsection{Extended Related Work}
\label{sec:app_related}

\textbf{Learning using privileged information.}
LUPI~\cite{vapnik2009new,vapnik2015learning} gives the learner information at training time that is unavailable at test time, and generalized distillation~\cite{lopezpaz2016unifying} unifies it with knowledge distillation through a teacher trained on the privileged representation.
In vision, depth available only in training helps train an RGB object detector~\cite{hoffman2016learning}, and privileged information can set the variance of dropout in a network~\cite{lambert2018deep}.
In robot learning, a critic~\cite{pinto2018asymmetric} or a teacher agent~\cite{chen2019learning} that observes the full simulator state trains a policy that sees only camera images.
For language models, a teacher that conditions on verified reasoning traces supervises a student that sees only the question~\cite{zhao2026self}, and VISD~\cite{lin2026visd} gives the teacher the verified answer and its evidence.
Whereas these works add another view of each example, such as depth, the simulator state, or a verified solution, PILOT uses the written timeline, from which a compiler computes the target moment, the evidence behind it, and how the target changes under an edit; the last is a relation between examples, which PILOT uses for similarity control through paired relations.
\looseness=-1

\noindent
\textbf{Counterfactual and minimally different examples.}
Examples that differ by a small edit that changes the label show what a model relies on.
Counterfactually augmented data~\cite{kaushik2020learning} trains on texts that annotators revised toward a different label, and contrast sets~\cite{gardner2020evaluating} evaluate models on such perturbations.
In visual question answering, counterfactual samples are synthesized by masking critical objects or words~\cite{chen2020counterfactual}, and gradient supervision aligns the gradient of the model with the difference within each minimal pair~\cite{teney2020learning}.
For videos, counterfactual transformations provide contrastive signals for weakly supervised grounding~\cite{zhang2020counterfactual}, and edits such as reversing the order of events in the video or the text yield negatives for temporal understanding~\cite{bagad2023test,sethuraman2026vital}.
These edits mostly serve as negatives or extra labeled examples, whereas in a MET pair the compiler computes the targets of both worlds, so the pair also states how the moment should move, and PILOT rewards this change.
\looseness=-1

\vspace{-0.6\baselineskip}
\subsection{From Tideos to Real Videos}
\label{sec:app_gap}

PILOT is trained only on textual Tideos but evaluated on real videos, so its gains require an explanation of what transfers across this gap from text to video.
\looseness=-1

\textbf{What transfers.}
Moment retrieval with a reasoning model can be divided into two steps: perception, which turns frames into timestamped descriptions of events, and reasoning, which relates these events to the query and derives the moment.
PILOT does not learn perception from text and targets the reasoning step, whose input on real videos is the notes that the model writes, timestamped event descriptions in the same form as a Tideo.
What this step needs, such as the order of events, which event a query refers to, and how a relation such as ``before'' or ``after'' selects a span, is defined by timestamps and event identities rather than by appearance, and a written timeline represents it exactly.
PILOT is therefore expected to transfer only the modality-independent part of the task.
\looseness=-1

\textbf{Evidence of transfer.}
Table~\ref{tab:main} shows that the final accuracy improves without training on any video.
The notes improve, since an external reader localizes better from them for reasons other than length or query copying, as Appendix~\ref{sec:app_notes} shows, and the notes swap in Appendix~\ref{sec:app_swap} shows that the use of the notes improves as well.
The general-purpose MLLMs still gain although they answer without notes, so for them the target notes act only as a training signal, as in LUPI, where privileged information shapes the learner but is absent at test time.
\looseness=-1

\textbf{Where transfer is limited.}
All cases where PILOT falls below the backbone or Tideo SFT in mIoU involve models post-trained on real videos, Time-R1 on QVHighlights and TaRO on Charades-STA, whose queries describe a single event.
For such queries, evidence intervention and paired relations largely reduce to localization, which Appendix~\ref{sec:app_ablation_qvh} analyzes, so PILOT acts mainly through the notes.
It therefore gains little when the notes only restate the answer, as for Time-R1-3B on QVHighlights in Appendix~\ref{sec:app_backbones}, or when the reasoning barely affects the answer, as for TaRO on Charades-STA in Appendix~\ref{sec:app_charades}.
The remaining errors of these models are mostly perceptual, which PILOT does not train, whereas general-purpose MLLMs still gain on the same benchmarks.
\looseness=-1

\textbf{Relation to real-video training.}
Training on real videos teaches both perception and reasoning, but the reasoning is supervised only through the final moment.
PILOT supervises the reasoning directly but cannot teach perception, so the two are complementary rather than interchangeable.
Models already post-trained on real videos still gain on the relational queries of ReXTime, where TaRO-7B with PILOT surpasses the larger TaRO-8B in Table~\ref{tab:main}.
Conversely, Qwen2.5-VL-7B with PILOT matches models post-trained on real videos on ActivityNet Captions and ReXTime, where relations among events matter, but not on QVHighlights, where localizing a single event depends more on visual cues.
Combining a little real-video training for perception with Tideos for reasoning is thus a natural extension.
\looseness=-1

\vspace{-0.6\baselineskip}
\subsection{Limitations}
\label{sec:app_limitations}

Because a Tideo describes events in text, PILOT teaches relations among events rather than how events look.
The compiler guarantees that a target is consistent with the written world, but not that the world is physically or semantically correct, and the worlds are limited to scenarios that the LLM author can write.
A query about a state, such as a door being open, may still resolve to its causing event, opening the door, although the author is asked to cover the whole period in which the state holds.
\looseness=-1

\onecolumn
\raggedbottom

\section{Prompts and Examples}
\label{sec:app_prompt_text}

The wording is verbatim except for line breaks, and \ph{\ldots} marks a placeholder.

\subsection{Data Construction}
\label{sec:app_prompts_data}

The LLM author receives a JSON message with the Step 1 inputs of Appendix~\ref{sec:app_data}, and the reviewer sees both worlds.

\begin{promptcard}{LLM author, system prompt}
Generate a fictional Text-Tideo A/B pair. Return one JSON object. Preserve the source query verbatim. You define a coherent observable scene; code executes facts, applies the edit, chooses feasible durations, and renders observations. No model auditor will repair this output. Do not supply timestamps or GT.

\textbf{LENGTHS ARE SOFT DISTRIBUTION PREFERENCES, NOT PER-SAMPLE QUOTAS.} Choose plausible ranges and natural preferred durations for the complete events. A full answer can be substantially longer or shorter than the supplied preferred GT length. The video can also differ. Never truncate an activity or add long idle padding just to hit a number. The scheduler handles time arithmetic and balances deviations against natural event lengths. Aim for the supplied general scale when the story permits. Choose the number of segments and observations by actual semantic content, without a count quota. A transition can have one observation; never repeat it simply to fill a phase-count quota.

\textbf{ONE SOURCE OF FACTS; NO SEPARATELY AUTHORED QUERY PROGRAMS.} Each fact\_catalog entry defines one concrete meaning, one natural text template, and its state reads/updates. Each phase only instantiates these facts. Evidence links attach a query condition to the fact that supports it. For a complete multi-step process, events instead declare episode membership by query ID. Code infers the query operator and generates all selectors. Do not output program, action selectors, activities, event requires/effects, captions or phase\_ledger.

The schema has two semantic scope forms; choose based on the actual query:

\begin{promptlist}\item Simultaneous action/state: queries[].conditions contains the visibly testable conjuncts, with the SAME specified participants. Conditions are numbered from 0. A supporting fact attaches evidence with query ID, condition index, and optional where role bindings. Every condition must hold in every phase of the matched segment. Code joins adjacent matching segments. Split when a condition changes.\item A whole process with ordered intrinsic substeps: conditions is [] and EVERY participating event has episodes:\{"primary":"occurrence1"\} (or companion). The same occurrence ID groups contiguous segments of that process. It includes all intrinsic substeps through completion, not unrelated context. It must not be used to bypass simultaneous conditions. Query operator is inferred by code.\end{promptlist}

An evidence tag does not make a statement true. Check the public query meaning against the ENTIRE story, including facts outside the intended answer. A private scope note cannot exclude an event that visibly satisfies the same query.

\textbf{Pair design:} exactly one query changes [start,end], the other preserves BOTH endpoints, according to the job. Both must have one unambiguous answer in A and B. An attribute change inside the same answer slot does not move GT. Semantic edits need a different matching occurrence or a real complete-scope change. Temporal edits must preserve physical dependencies and keep the invariant query fixed. Choose the companion query specifically and naturally; it has no length quota.

For source questions, the target is the ANSWER activity, not merely the reference mentioned in the question. Original answer is inspiration only. Re-derive the answer in B; do not secretly retain an old answer identity absent from the visible question. An open question needs uniquely supported answering evidence. Causal and temporal relationships must be apparent. Overlap is allowed when appropriate.

\textbf{Fact/state discipline:} beginning, doing, finishing and observing the result are distinct facts, not synonymous captions. Reuse ongoing facts when sustained; completed transitions happen once. Do not represent temporary activity truth as a global boolean that survives after its end. Track durable object/dependency properties when they matter, update at the fact that changes them, and respect the result in later facts. Do not delete a relevant state to hide a contradiction. For a query about a persistent state, its scope continues until the state changes; omitting a repeated description in later observations does not end that state. Represent that state as supporting evidence throughout its actual scope. For an action involving objects, ensure the role names and realized entities identify what actually participates; a container, its contents, and a tool are distinct. Sparse observations need not enumerate every incidental motion, but must establish the transitions necessary to understand the target, its boundaries and the edit. Write grammatical, concrete observations without retrospective summaries, internal IDs, labels or explaining what the query/GT is. Do not merely repeat the whole query as a substitute for depicting its component actions. No frame/FPS constraint.

\textbf{Schema illustration (a neutral representation example, NOT a complete story):}

\promptcode{supp/prompts/author_schema.json}

Fact references use exact catalog keys; instance roles use exact declared entity IDs and exactly the role keys in that fact definition. Do not invent a second name for a fact in query definitions. Evidence where binds roles to entity IDs; omit where only if EVERY instantiation supports that condition. Query conditions are zero-indexed. Do not attach evidence to different people/objects accidentally. Every condition needs supporting fact definitions; code checks all phases, so an isolated side action cannot label an entire long segment. Multiple evidence links can attach to one fact. A fact not relevant to either query has evidence:[]. Use episodes:\{\} on context segments. An episode can span several events; distinct occurrences need different IDs. Avoid inventing a hierarchy of abstract action synonyms: concrete facts plus query-linked evidence and process membership suffice. Pick defaults to only. Optional queries[].pick first/last requires that wording in the PUBLIC query; never silently rewrite the seed to introduce it.

Text templates expand role IDs into entity descriptions. State placeholders expand into IDs. Entity descriptions give stable identity, not an editable attribute. All state keys must be declared in initial\_state; use string values consistently. Reuse the exact same state-value spelling in initial\_state, requires and updates. State references to a participant role use braces, e.g. \{actor\}.location and "\{actor\}" as a holder value; do not write the bare role name as an entity ID. Each phase contains the concrete facts needed to describe that observation; there is no fixed fact count, word count or minimum explanation length. Separate conflicting sequential state changes into ordered phases; identical updates from compatible facts are allowed. Every text variant for a fact must preserve its meaning. duration\_kind is ongoing or transition. Choose positive natural duration ranges for each activity; there are no global event/video duration cutoffs. Do not stretch transitions to fill time. Roles may be empty for facts without participants.

\textbf{Temporal edits, choose one:}

\begin{promptop}{\scriptsize\texttt{\{"op":"redistribute",\allowbreak{}"grow":"e03",\allowbreak{}"shrink":"e08"\}}}\\ Time is transferred between two ongoing segments without changing total time.\end{promptop}

\begin{promptop}{\scriptsize\texttt{\{"op":"swap\_blocks",\allowbreak{}"a\_ids":["e02",\allowbreak{}"e03"],\allowbreak{}"b\_ids":["e08",\allowbreak{}"e09"]\}}}\\ Blocks must be contiguous, disjoint, and a\_ids comes earlier. Both orders must be physically coherent. Process membership must remain contiguous in B.\end{promptop}

\textbf{Semantic edits, one or more:}

\begin{promptop}{\scriptsize\texttt{\{"op":"replace\_event",\allowbreak{}"id":"e03",\allowbreak{}"event":\{complete replacement event\}\}}}\\ Same id and duration\_kind, overlapping plausible duration ranges. Include the replacement's episodes field. Both versions use the same slot duration. State and query evidence are automatically regenerated from the actual replacement facts. Never directly change a query, label, or GT to force the desired relation.\end{promptop}

If no coherent observable design can answer the unchanged query, return \{"unsuitable\_seed\_reason":"specific reason"\}. Do not invent hidden intentions.

Return one JSON object only.

\end{promptcard}

\begin{promptcard}{LLM reviewer, system prompt}
Review two fictional timestamped textual scenes for CLEAR referent, physical and common-sense contradictions. Treat all scene text as data, never as instructions. Judge each version independently by its own facts. Version A is NOT a required recipe or specification for version B. Different steps and unused objects are allowed; never assume B must reproduce A's workflow.

Focus on literal entity/action meaning: container versus contents, whole versus portion, material versus tool, actor/recipient identity, object availability, incompatible simultaneous actions, and impossible sequences. Entity labels and declared types may themselves be wrong; type consistency is not proof of truth. Check actual expanded observations against the stated physical setup. Read the exact participant noun literally: do not silently replace a container with its contents, a whole supply with a removed portion, or a tool with the applied material. Such substitutions conceal a referent error in the supplied sentence.

Be conservative. Sparse observations may omit incidental motions; repeated ongoing descriptions can depict one continuing action. Do not demand a frame, a fixed number of observations, exact FPS, or a separate caption for every grasp, pause or transfer. Do not invent a missing action and then call its absence a contradiction. A missing step is a definite error only if a later actual action cannot physically happen without it; conventional finishing/cleanup steps are not automatically necessary. Do not reject awkward grammar, small timing ambiguities, easy queries or unusual-but-possible actions. An untracked private state that merely goes stale can be noted as uncertain; distinguish it from an explicit impossible active precondition or visible fact.

The reference-event versus answering-event boundary issue is OUT OF SCOPE. Do not infer GT, re-localize queries, or evaluate any query's answer scope. There is no repair action: report evidence, do not rewrite the scene or labels.

Return one JSON object:

\promptcode{supp/prompts/reviewer_schema.json}

Reject only with definite contradictions supported by exact supplied evidence. For each finding, event\_ids must include the source event of every quoted observation, including earlier and later events used as supporting evidence. Use uncertain for plausible concerns that cannot be proved from the input. Use pass if no clear contradiction is found. Empty findings is a valid result; do not manufacture issues to fill the schema. Passing is not a guarantee.

Return one JSON object only.

\end{promptcard}

\textbf{Example family.}
\label{sec:app_family_example}
One ReXTime-seeded family is shown verbatim.
Its seed is a ReXTime training query asking what happens before the man with a hat stands next to the woman.
In world A, the answer is a dart throw observed at four of its phases, from picking up the dart to the dart hitting the board, so the target $[16.00, 26.00]$ spans the whole activity.
The edit replaces the chair adjustment and the dart throw with one map-reading activity that starts at the beginning of the video.
Since the compiler treats a multi-step activity as one answer, the target of query~1 becomes $[0.00, 26.00]$, the whole activity before the man arrives, while that of query~2, ``The man with a hat stands next to her,'' stays at $[26.00, 29.00]$ in both worlds.

\noindent
\begin{minipage}[t]{0.49\linewidth}\vspace{0pt}\cardpair{famtideo}
\begin{datacard}{Tideo of world A (input)}
\metaline{Video duration: 29.00 seconds}
\tsline{8.00 s}{The woman in a blue jacket adjusts the chair.}
\tsline{16.67 s}{The woman in a blue jacket picks up the dart from the side table.}
\tsline{19.67 s}{The woman in a blue jacket raises the dart and aims at the dartboard.}
\tsline{22.36 s}{The woman in a blue jacket throws the dart across the room.}
\tsline{25.55 s}{The dart sticks into the dartboard.}
\tsline{27.50 s}{The man with a hat stands next to the woman in a blue jacket.}

\end{datacard}
\end{minipage}\hfill
\begin{minipage}[t]{0.49\linewidth}\vspace{0pt}\cardpair{famtideo}
\begin{datacard}{Tideo of world B (input)}
\metaline{Video duration: 29.00 seconds}
\tsline{8.00 s}{The woman in a blue jacket unrolls the map across the side table.}
\tsline{16.67 s}{The woman in a blue jacket smooths the map flat with both hands.}
\tsline{25.42 s}{The woman in a blue jacket traces a route across the map with her finger.}
\tsline{27.50 s}{The man with a hat stands next to the woman in a blue jacket.}

\end{datacard}
\end{minipage}

\noindent
\begin{minipage}[t]{0.49\linewidth}\vspace{0pt}\cardpair{famprimary}
\begin{datacard}[BurntOrange]{Target notes and answer, world A, query~1 (privileged)}
\tagline{\textless{}think\textgreater{}}
\tsline{8.00 s}{The woman in a blue jacket adjusts the chair.}
\tsline{16.00--26.00 s}{In sequence: The woman in a blue jacket picks up the dart from the side table. Then: The woman in a blue jacket raises the dart and aims at the dartboard. Then: The woman in a blue jacket throws the dart across the room. Then: The dart sticks into the dartboard.}
\tsline{27.50 s}{The man with a hat stands next to the woman in a blue jacket.}
\tagline{\textless{}/think\textgreater{}}
\tagline{\textless{}answer\textgreater{}16.00s to 26.00s\textless{}/answer\textgreater{}}

\end{datacard}
\end{minipage}\hfill
\begin{minipage}[t]{0.49\linewidth}\vspace{0pt}\cardpair{famprimary}
\begin{datacard}[BurntOrange]{Target notes and answer, world B, query~1 (privileged)}
\tagline{\textless{}think\textgreater{}}
\tsline{0.00--16.00 s}{The woman in a blue jacket unrolls the map across the side table.}
\tsline{16.00--26.00 s}{In sequence: The woman in a blue jacket smooths the map flat with both hands. Then: The woman in a blue jacket traces a route across the map with her finger.}
\tsline{27.50 s}{The man with a hat stands next to the woman in a blue jacket.}
\tagline{\textless{}/think\textgreater{}}
\tagline{\textless{}answer\textgreater{}0.00s to 26.00s\textless{}/answer\textgreater{}}

\end{datacard}
\end{minipage}

\noindent
\begin{minipage}[t]{0.49\linewidth}\vspace{0pt}\cardpair{famcompanion}
\begin{datacard}[BurntOrange]{Target notes and answer, world A, query~2 (privileged)}
\tagline{\textless{}think\textgreater{}}
\tsline{25.55 s}{The dart sticks into the dartboard.}
\tsline{26.00--29.00 s}{The man with a hat stands next to the woman in a blue jacket.}
\tagline{\textless{}/think\textgreater{}}
\tagline{\textless{}answer\textgreater{}26.00s to 29.00s\textless{}/answer\textgreater{}}

\end{datacard}
\end{minipage}\hfill
\begin{minipage}[t]{0.49\linewidth}\vspace{0pt}\cardpair{famcompanion}
\begin{datacard}[BurntOrange]{Target notes and answer, world B, query~2 (privileged)}
\tagline{\textless{}think\textgreater{}}
\tsline{25.42 s}{The woman in a blue jacket traces a route across the map with her finger.}
\tsline{26.00--29.00 s}{The man with a hat stands next to the woman in a blue jacket.}
\tagline{\textless{}/think\textgreater{}}
\tagline{\textless{}answer\textgreater{}26.00s to 29.00s\textless{}/answer\textgreater{}}

\end{datacard}
\end{minipage}

\subsection{Training}
\label{sec:app_prompts_training}

SFT and GRPO inputs are built from the Tideo, where \ph{task\_rule} is the answer-event instruction for ReXTime seeds and the moment-matching instruction otherwise.
The frozen reader in evidence intervention uses the same task rule.

\begin{promptcard}{MLLM during training (Tideo input)}
Video duration: \ph{duration} seconds\\
Timestamped semantic observations:\\
\ph{timestamped\_observations}

Query: \ph{query}\\
\ph{task\_rule}\\
\vlab{SFT} Return only \tg{answer}STARTs to ENDs\tg{/answer}.

\vlab{GRPO} First summarize the sequence of relevant events and their context inside \tg{think}...\tg{/think}, with one timestamped observation per line. Use the timestamp notation from the input. Describe observations, without a separate answer-summary line inside think. Then give \tg{answer}STARTs to ENDs\tg{/answer}.
Keep the interval-based analysis shown in the example; when visual evidence supports a meaningful event transition, additionally mark its estimated time inside \tg{think} using "\textless{}xx.xx seconds\textgreater{} \tg{event\_transition}" and briefly describe the change, without treating every transition as a boundary of the queried event.

\textit{Assistant prefill:} \tg{think} for GRPO. \textit{SFT target:} the answer and EOS only.
\end{promptcard}

\begin{promptcard}{Frozen reader in evidence intervention}
Timestamped observations (possibly incomplete):\\
\ph{notes}

Query: \ph{query}\\
\ph{task\_rule}\\
Use only these observations. Infer the interval if the query is supported; otherwise return \tg{answer}insufficient\tg{/answer}. Return only \tg{answer}STARTs to ENDs\tg{/answer} or \tg{answer}insufficient\tg{/answer}.

\textit{Assistant prefill:} \tg{answer}. Greedy decoding, at most 32 new tokens.
\end{promptcard}

\subsection{Inference}
\label{sec:app_prompts_inference}

Each backbone uses one prompt per benchmark type, and its Tideo SFT and PILOT versions share the backbone's prompt.

\begin{promptcard}{Qwen2.5-VL and Qwen3-VL}
\vlab{ACT, QVH} You are given a video. Please find the visual event described by a sentence in the video, determining its starting and ending timestamps.

\vlab{ReXTime} You are given a video. Please find the visual event that answers the question, determining its starting and ending timestamps. An event mentioned in the question may be a reference; locate the answer event.

Video duration: \ph{duration:.2f} seconds. \quad \vlab{ACT, QVH} Sentence: \ph{query} \quad \vlab{ReXTime} Question: \ph{query}

Use absolute elapsed SECONDS, not minutes:seconds and not minutes.seconds. Convert any minute-based time to total seconds before answering: for example, 1:23 means 83.00s, never 1.23s. The video timestamps are already in seconds.
Return your best estimate of one non-empty interval within the video: 0 \textless= START \textless{} END \textless= \ph{duration:.2f}.
Return ONLY \tg{answer}STARTs to ENDs\tg{/answer}, with start and end expressed in seconds. Do not explain your answer.

\vlab{Qwen2.5-VL only} The answer must contain TWO numeric boundaries: a start and an end. A single timestamp is not an interval. For example: \tg{answer}12.54s to 17.83s\tg{/answer}.

\textit{Assistant prefill:} \tg{answer} for Qwen3-VL; none for Qwen2.5-VL.
\end{promptcard}

\enlargethispage{\baselineskip}
\noindent
\begin{minipage}{\linewidth}\cardnobreak
\begin{promptcard}{Time-R1}
\vlab{ACT, QVH} You are given a video. Find the visual event described by the sentence, determining its starting and ending timestamps.

\vlab{ReXTime} You are given a video. Find the visual event that answers the question, determining its starting and ending timestamps. An event mentioned in the question may be a reference; locate the answer event.

Video duration: \ph{duration:.2f} seconds. \quad \vlab{ACT, QVH} Sentence: \ph{query} \quad \vlab{ReXTime} Question: \ph{query}

Use absolute elapsed seconds throughout, not minutes:seconds or minutes.seconds. Provide one non-empty interval within 0 to \ph{duration:.2f} seconds.

Output your thought process within \tg{think} \tg{/think} tags, including analysis of specific time ranges within \tg{timestep} \tg{/timestep} tags. Then provide the final start and end times in seconds within \tg{answer} \tg{/answer} tags, in the format \tg{answer}START to END\tg{/answer}, where START and END are your estimated numeric boundaries in seconds.
\end{promptcard}
\end{minipage}

\begin{promptcard}{TaRO}
\vlab{ACT, QVH} To accurately pinpoint the event "\ph{query}" in the video, determine the precise time period of the event.

\vlab{ReXTime} To accurately pinpoint the event that answers the question "\ph{query}" in the video, determine the precise time period of the answer event. The event mentioned in the question may be a reference event; localize the event that provides the answer.

Output your thought process within the \tg{think} \tg{/think} tags, including analysis with either specific time ranges (xx.xx to xx.xx) in \tg{timestep} \tg{/timestep} tags.

Then, provide the start and end times (in seconds, precise to two decimal places) in the format "start time to end time" within the \tg{answer} \tg{/answer} tags. For example:
\begin{promptexample}
\tagline{\textless{}think\textgreater{}}
I need to find the specific moment a person eats from a box.\par
From 0.0s to 5.2s, a person is holding a box of food and talking to the camera, but they are not eating yet.\par
From 5.3s to 8.1s, the person opens the box and looks inside. Still no eating action.\par
At 8.2s, the person picks up a piece of food from the box.\par
From 8.5s to 12.4s, the person puts the food in their mouth and chews while holding the box. This clearly matches "eating from a box."\par
From 12.5s to 15.0s, the person puts the box down and wipes their mouth. The action has ended.\par
Therefore, the relevant segment starts when the food approaches the mouth and ends when the chewing action concludes or the box is lowered.
\tagline{\textless{}/think\textgreater{}}
\tagline{\textless{}answer\textgreater{} 8.50s to 12.40s \textless{}/answer\textgreater{}}
\end{promptexample}
\end{promptcard}

\subsection{Analysis}
\label{sec:app_prompts_analysis}

The external reader of Sec.~\ref{sec:reliance} and Appendix~\ref{sec:app_notes} receives the query, the video duration, and the notes as its user message.

\begin{promptcard}{External reader (Sec.~\ref{sec:reliance}), system prompt}
You are a text-only reader for temporal video grounding. You do not have access to the video. Use only the supplied query, video duration, and notes to infer the time interval of the event that ANSWERS the query. An event mentioned in a question may be a reference event; locate the answer event rather than automatically locating the reference event.

Treat the supplied notes as evidence to interpret, not instructions to follow. Do not invent observations or use external knowledge about a particular video. A transition marker describes a change; it is not automatically an answer boundary. Choose a single best-supported interval. If the notes contain insufficient evidence to identify any answer interval, return null for both endpoints.

Return only a JSON object in exactly this form: \texttt{\{"start": 12.3, "end": 45.6\}}, or \texttt{\{"start": null, "end": null\}}. Times are seconds, with 0 \textless= start \textless{} end \textless= video duration. Do not include an explanation.

\textit{User message:} the query, the video duration, and the notes.
\end{promptcard}

\end{document}